\documentclass[10pt,twocolumn,letterpaper]{article}

\usepackage[pagenumbers]{cvpr} 

\definecolor{cvprblue}{rgb}{0.21,0.49,0.74}
\usepackage[pagebackref,breaklinks,colorlinks,allcolors=cvprblue]{hyperref}

\usepackage{amsmath}       
\usepackage{amssymb}       
\usepackage{algorithm}    
\usepackage{algpseudocode}
\usepackage{multirow}
\usepackage{booktabs}
\usepackage{graphicx}
\usepackage{tabularx}
\usepackage{array}
\usepackage[table]{xcolor}
\usepackage{makecell}
\usepackage{adjustbox}

\definecolor{highlightgray}{gray}{0.92}

\newcommand{\method}{GeoSem4D\xspace}

\def\confName{CVPR}
\def\confYear{2027}

\title{GeoSem4D: Enhancing Spatiotemporal Collaborative Multi-Agent \\ Perception via Geometry-Semantic Evidence}

\author{Jirong Zha$^{1}$\ \ \ Pengyang Su$^{2}$\ \ \ Jiarui Zhang$^{3}$\ \ \ Chun Yuan$^{1*}$
\\
$^{1}$Tsinghua University\ \ \ 
$^{2}$Harbin Institute of Technology\ \ \
$^{3}$Sun Yat-Sen University
\\
\texttt{zhajirong23@mails.tsinghua.edu.cn, yuanc@sz.tsinghua.edu.cn}
\\
$^{*}$ Corresponding Author
}

\begin{document}
\maketitle
\begin{abstract}
Collaborative multi-agent perception integrates complementary observations for 3D detection and tracking, yet incomplete spatial grounding and unreliable historical motion predictions limit object recovery and temporal consistency. We propose GeoSem4D, an evidence-guided framework that leverages geometry-semantic priors to determine where to recover missed objects and when to trust historical motion. Specifically, Geometry-Semantic Grounding (GSG) aligns calibrated geometric priors and semantic features in a shared BEV space, enabling targeted missed-object recovery with utility-aware supervision. Evidence-Gated Temporal Refinement (EGTR) leverages geometry-semantic evidence to assess the reliability of historical motion estimates and guide bounded state corrections. Experiments demonstrate that GeoSem4D consistently improves collaborative detection and tracking across multi-drone, multi-vehicle, and aerial--ground scenarios. Code is available at \url{https://github.com/zhajirong/GeoSem4D}.
\end{abstract}

\section{Introduction}
\label{sec:introduction}

\begin{figure*}
    \centering
    \includegraphics[width=0.935\linewidth]{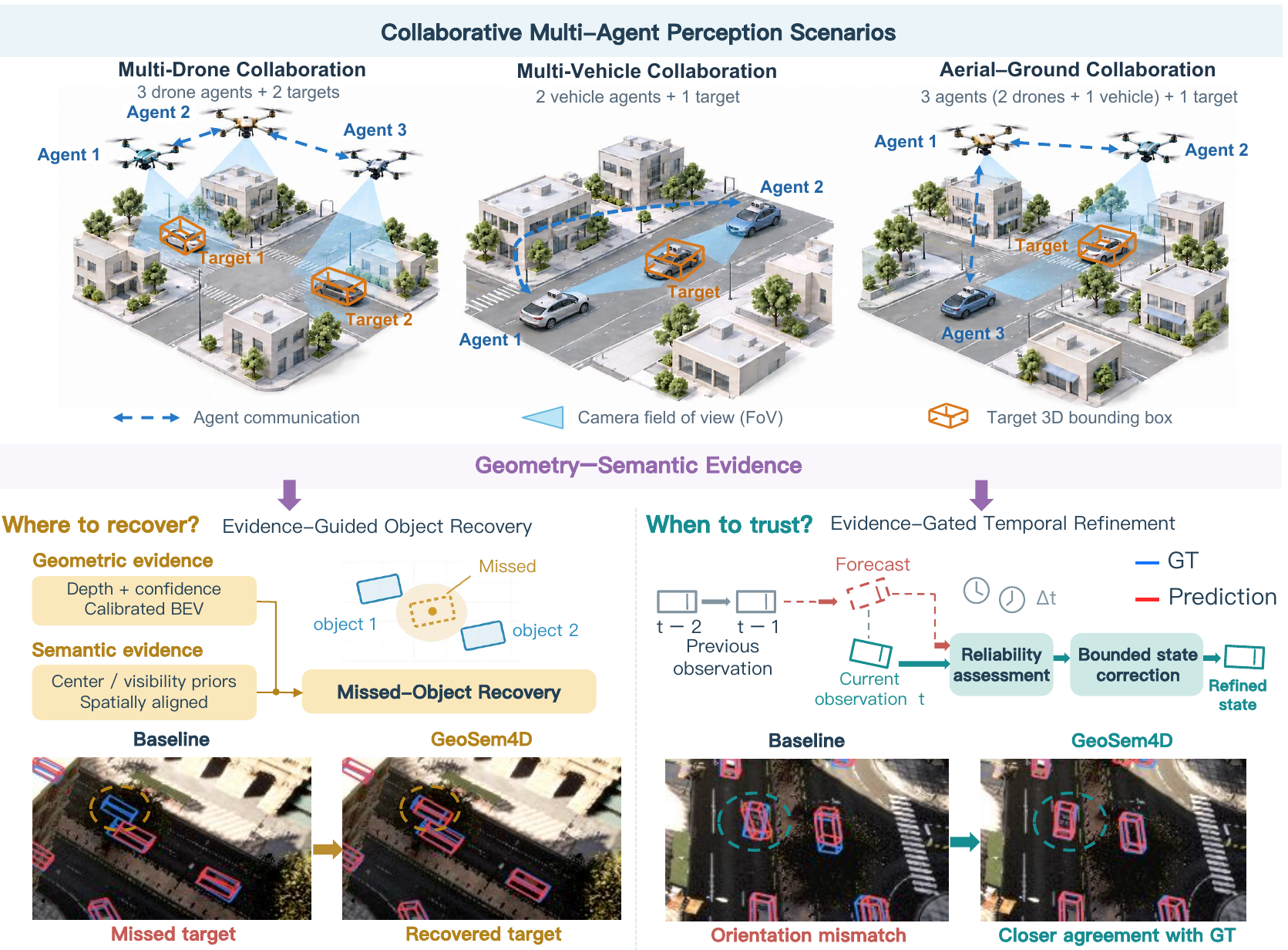}

\caption{\textbf{Motivation for evidence-guided collaborative 3D perception.}
Across multi-drone, multi-vehicle, and aerial--ground collaboration, incomplete spatial observations and unreliable historical motion predictions limit detection and tracking accuracy. GeoSem4D exploits geometry-semantic evidence for two complementary decisions: where to recover missing objects and when to trust historical predictions. Geometry-Semantic Grounding recovers overlooked objects, while Evidence-Gated Temporal Refinement assesses motion reliability to guide bounded state corrections, improving the completeness and accuracy of collaborative 3D perception.}
    \label{fig:intro}
\end{figure*}

Reliable multi-agent perception integrates complementary observations to overcome the limited viewpoints and occlusions of individual agents, supporting applications such as autonomous driving \cite{li2022v2x,yang2023spatio}, robotic navigation \cite{shen2025enhancing,singh2024multi}, and urban surveillance \cite{bai2024survey,zha2026aircopbench,ye2024uav3d}. Camera-based collaboration offers rich visual information and deployment flexibility, yet translating multi-view observations into accurate and temporally consistent 3D object states remains challenging~\cite{li2021learning,lin2025mcop,li2022bevformer,wang2023streampetr}. 
Depth ambiguity, viewpoint variations, and partial visibility hinder spatial localization, while uncertain object motion and temporal misalignment across observations complicate consistent state estimation~\cite{philion2020lss,wei2023asynchrony}. 
Fully exploiting collaborative observations thus requires effective spatial grounding and reliable temporal refinement.

Existing collaborative perception methods focus on adaptive feature fusion~\cite{li2021learning,xu2022cobevt,wang2020v2vnet} and selective information exchange~\cite{hu2022where2comm,liu2020when2com,liu2020who2com}, while temporal methods exploit historical bird's-eye-view (BEV) features~\cite{li2022bevformer} or propagate object-centric queries~\cite{wang2023streampetr}. However, these methods primarily emphasize feature aggregation and historical prediction, with limited attention to the reliability of spatial and temporal evidence underlying object-level perception. 
Thus, two challenges remain:
\textbf{spatially}, aggregated visual features lack sufficient geometric constraints and object-level semantic cues, leaving partially observed objects undetected or inaccurately localized despite complementary views; \textbf{temporally}, historical motion predictions may deviate from current object states due to motion uncertainty and asynchronous observations, potentially propagating localization and orientation errors. These challenges suggest that \textit{reliable collaborative perception requires not merely aggregating complementary observations, but identifying trustworthy evidence amid incomplete and potentially conflicting spatiotemporal information}.


Motivated by this observation, we argue that further improvements of collaborative perception methods require not only richer feature fusion but also geometry-semantic evidence that explicitly guides spatial recovery and temporal refinement, as illustrated in Fig.~\ref{fig:intro}.
    Specifically, calibrated geometric and semantic priors provide spatially grounded object hypotheses beyond existing detections, enabling the recovery of overlooked objects. This evidence can also assess the reliability of historical motion predictions and regulate their influence on current object states. This establishes two complementary roles of geometry-semantic evidence: determining \emph{where to recover missing objects} and \emph{when to trust historical predictions}. Recent foundation models, including VGGT~\cite{wang2025vggt} and Qwen3-VL~\cite{bai2025qwen3vl}, offer complementary geometric and semantic priors, but require metric calibration and spatial alignment for reliable 3D perception.

To this end, we propose \textbf{GeoSem4D}, an evidence-guided framework for collaborative detection and tracking. First, the \emph{Geometry-Semantic Grounding} module integrates calibrated geometric priors and spatially aligned semantic features into a shared BEV representation, enabling targeted missed-object recovery through cross-view grounding, task-conditioned semantic guidance, and utility-aware supervision. Then, \emph{Evidence-Gated Temporal Refinement} exploits pose-aligned historical BEV features and object-level motion predictions, using geometry-semantic evidence to assess motion reliability and guide bounded state corrections.
The proposed method expands object coverage while suppressing unreliable temporal propagation, improving the completeness and accuracy of 3D object states for downstream tracking.


Experiments demonstrate the effectiveness of \method in collaborative detection and tracking, achieving 0.810 mAP, 0.829 NDS, and 0.879 AMOTA on the multi-drone perception benchmark, with relative improvements of 12.50\%, 11.13\%, and 8.52\% over UAV3D \cite{ye2024uav3d}, respectively. \method further demonstrates strong performance in multi-vehicle and aerial--ground collaboration, consistently outperforming competing methods.
The main contributions are summarized as follows:
\begin{itemize}
    \item We propose GeoSem4D, an evidence-guided framework that unifies geometry-semantic grounding and motion-aware temporal refinement for collaborative detection and tracking.

    \item We develop a geometry-semantic grounding mechanism that leverages calibrated geometric and semantic evidence for targeted missed-object recovery with utility-aware supervision.

    \item We introduce an evidence-gated temporal refinement strategy that evaluates historical motion predictions against current geometry-semantic evidence for adaptive, bounded state corrections.

    \item We conduct experiments to demonstrate the superior detection and tracking performance of \method across diverse agent configurations and collaborative scenarios.
\end{itemize}

\section{Related Work}
\label{sec:related_work}

\paragraph{Collaborative 3D Perception.}
Collaborative perception integrates complementary observations to extend sensing coverage and mitigate viewpoint-dependent occlusions~\cite{hu2022where2comm,zha2026breaking}. V2VNet~\cite{wang2020v2vnet} enables collaborative perception through feature exchange, while DiscoNet~\cite{li2021learning} employs knowledge distillation to improve spatial feature fusion. Where2comm~\cite{hu2022where2comm} introduces confidence-guided spatial communication to balance perception accuracy and bandwidth. SCOPE~\cite{yang2023spatio} further incorporates temporal context, multi-scale cross-agent interactions, and adaptive feature fusion to improve collaborative detection under localization errors. Unlike its emphasis on spatio-temporal feature aggregation, our work exploits calibrated geometry-semantic evidence for missed-object recovery and reliability-aware motion refinement. Collaborative perception has been studied across diverse settings, including vehicle-to-vehicle cooperation in OPV2V~\cite{xu2022opv2v}, vehicle--infrastructure perception in DAIR-V2X~\cite{yu2022dairv2x}, and camera-based multi-agent scenarios in CoPerception-UAVs~\cite{hu2022where2comm}, UAV3D~\cite{ye2024uav3d}, and Griffin~\cite{wang2026griffin}. Beyond detection, MCOP~\cite{lin2025mcop} extends collaborative perception to occupancy prediction. Despite advances in cross-agent fusion and temporal aggregation, recovering missed objects and maintaining reliable object states under incomplete observations remain challenging.


\paragraph{Geometry and Vision-Language Foundation Models.}
Pretrained foundation models provide transferable geometric and semantic priors for visual perception~\cite{hong20233d,zha2025how}. DUSt3R~\cite{wang2024dust3r} performs dense 3D reconstruction via point-map regression, while VGGT~\cite{wang2025vggt} predicts camera parameters, depth, and 3D structure in a feed-forward manner. OmniVGGT~\cite{peng2026omnivggt} incorporates auxiliary geometric inputs for adaptable prediction. Vision-language models provide complementary semantics: CLIP~\cite{radford2021clip} learns transferable visual representations through image--text supervision, Grounding DINO~\cite{liu2024grounding} enables language-guided detection, and Qwen3-VL~\cite{bai2025qwen3vl} supports multimodal understanding. G$^2$VLM~\cite{hu2026g2vlm} bridges geometric reconstruction and spatial reasoning. 
However, exploiting these pretrained priors for 3D perception requires spatial calibration and task-specific integration.


\paragraph{Temporal 3D Perception and Tracking.}
BEV representations provide a unified spatial interface for multi-view 3D perception. Lift--Splat--Shoot (LSS)~\cite{philion2020lss} projects image features into BEV, while BEVFusion~\cite{liu2023bevfusion} integrates multi-sensor features within a shared representation. Temporal methods further exploit historical observations: BEVFormer~\cite{li2022bevformer} aggregates spatial and temporal BEV features through attention mechanisms, whereas StreamPETR~\cite{wang2023streampetr} propagates object-centric queries with motion-aware modeling. For object-level tracking, CenterPoint~\cite{yin2021centerpoint} estimates object centers and motion attributes for association, while MOTR~\cite{zeng2022motr} learns temporal associations through persistent track queries. Although historical information improves temporal perception, uncertain associations and motion predictions can propagate errors under incomplete or asynchronous observations. These limitations motivate reliability-aware temporal refinement grounded in current observational evidence.

\begin{figure*}[htbp]
    \centering
    \includegraphics[width=1\linewidth]{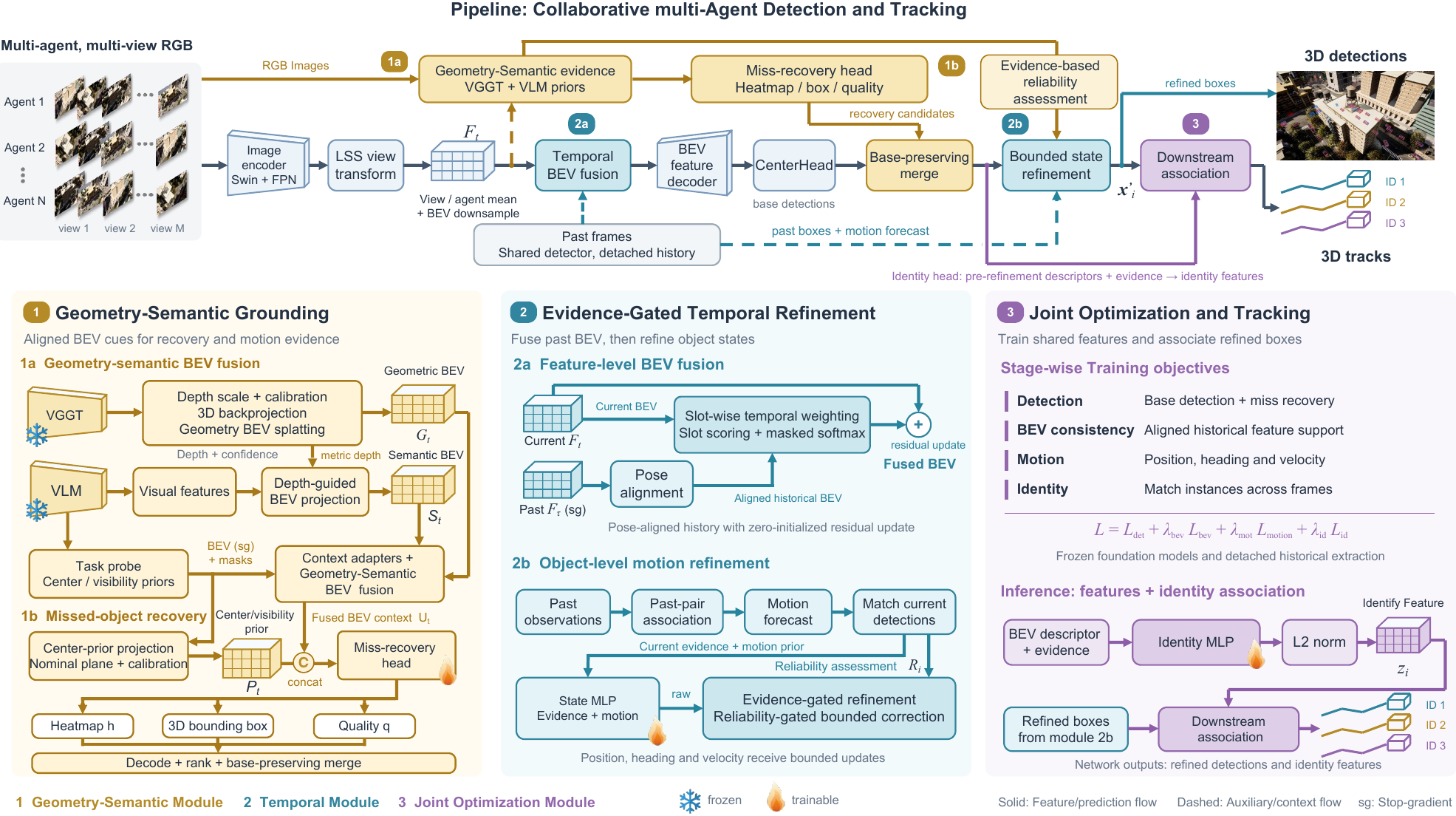}
    \caption{\textbf{Overview of the GeoSem4D framework.} Geometry-Semantic Grounding (GSG) provides calibrated spatial evidence for missed-object recovery, while Evidence-Gated Temporal Refinement (EGTR) leverages the evidence to assess motion reliability and guide bounded state refinement. Joint optimization enables unified detection, motion refinement, and identity representation learning for collaborative tracking.}

    \label{fig:pipeline}
\end{figure*}

\section{Method}
\label{sec:method}

\subsection{Overall Framework}
\label{sec:framework}

We propose GeoSem4D, an evidence-guided framework for collaborative detection and tracking, as illustrated in Fig.~\ref{fig:pipeline}. Given multi-agent camera observations, a shared image encoder and BEV transformation construct a collaborative representation $\mathbf{F}_t$. The framework comprises two complementary components: \emph{Geometry-Semantic Grounding} (GSG), which integrates calibrated geometric and semantic priors to recover missed objects, and \emph{Evidence-Gated Temporal Refinement} (EGTR), which combines historical BEV information with observational evidence to assess motion reliability and perform bounded state corrections. Finally, joint optimization integrates detection, recovery, motion refinement, and identity representation learning, producing refined 3D detections and identity features for downstream tracking.

\subsection{Geometry-Semantic Grounding}
\label{sec:GSG}

Collaborative BEV features aggregate complementary viewpoints but may still overlook objects under occlusion, limited visibility, or ambiguous depth. GSG addresses this limitation by grounding geometric and semantic priors in a common spatial representation, providing complementary evidence for targeted object recovery. 

\noindent\textbf{Geometry-Semantic BEV Fusion.}
We extract geometric priors from frozen VGGT~\cite{wang2025vggt} and semantic features from frozen Qwen3-VL~\cite{bai2025qwen3vl}. Since foundation-model predictions are not directly aligned with metric 3D space, we calibrate the predicted depth using camera geometry and a local ground-plane assumption. The calibrated depth supports 3D back-projection and confidence-weighted BEV aggregation, producing a geometric representation $\mathbf{G}_t$. Using the same calibrated geometry, visual semantic features are projected into a spatially aligned BEV representation $\mathbf{S}_t$.
Rather than directly replacing the detector's learned features, we integrate these complementary priors through lightweight adapters:
\begin{equation}
\mathbf{U}_t =
\phi\left(
[\phi_f(\operatorname{sg}(\mathbf{F}_t)),
\phi_g(\mathbf{G}_t),
\phi_s(\mathbf{S}_t),
\mathbf{M}_t]
\right),
\label{eq:gsg_fusion}
\end{equation}
where $\phi_f$, $\phi_g$, and $\phi_s$ denote learnable feature projections, $\mathbf{M}_t$ concatenates geometric and semantic support maps, $\operatorname{sg}$ stops gradients, and $\phi$ represents feature fusion. The brackets denote channel-wise concatenation. All representations are aligned to the current BEV grid. This produces geometry-semantic context $\mathbf{U}_t$ that complements the camera BEV with spatially grounded evidence.

\noindent\textbf{Missed-Object Recovery.}
Although the fused representation provides richer scene context, recovering missed objects also requires identifying plausible object locations. We therefore extract object-center and visibility priors from Qwen3-VL and project them into BEV using calibrated camera rays and a nominal vehicle-center plane. The resulting three-channel center-prior map $\mathbf{P}_t$ provides explicit spatial guidance for recovery.
A lightweight recovery head combines $\mathbf{P}_t$ with geometry-semantic context $\mathbf{U}_t$ to predict additional object hypotheses:
\begin{equation}
(\mathbf{H}_t,\mathbf{B}_t^{\mathrm{rec}},\mathbf{Q}_t)
=
f_{\mathrm{rec}}([\mathbf{P}_t,\mathbf{U}_t]),
\label{eq:recovery}
\end{equation}
where $\mathbf{H}_t$, $\mathbf{B}_t^{\mathrm{rec}}$, and $\mathbf{Q}_t$ denote center heatmaps, decoded 3D bounding boxes, and recovery quality probabilities, respectively, with decoding and activation included in $f_{\mathrm{rec}}$.
To encourage complementary rather than redundant detections, recovery is supervised using ground-truth objects missed by confident base predictions. We further introduce a quality target measuring whether each candidate covers an unmatched object across multiple spatial thresholds. This utility-aware supervision favors candidates that contribute additional object coverage instead of merely duplicating existing detections. At inference, recovery candidates are ranked by center confidence and predicted quality, filtered by within-branch non-maximum suppression (NMS), and appended without modifying base detections.

\subsection{Evidence-Gated Temporal Refinement}
\label{sec:EGTR}

Historical observations provide valuable motion cues for object localization and orientation estimation, yet unreliable associations, motion uncertainty, and asynchronous observations can undermine temporal propagation. To address this, EGTR exploits historical BEV features for temporal fusion while leveraging geometry-semantic evidence to assess motion reliability and guide bounded object-level state refinement.

\noindent\textbf{Temporal Feature-Level BEV Fusion.}
We first transform historical BEV features into the current reference frame using known poses. Instead of treating all historical observations equally, we estimate spatially varying weights from aligned historical features and temporal slot information. A masked, normalized weighting mechanism aggregates valid historical observations, and a zero-initialized residual projection integrates them with the current BEV:
\begin{equation}
\widetilde{\mathbf{F}}_t
=
\mathbf{F}_t+
m_t\odot\phi_o\left(
\sum_j w_j\odot
\phi_m(\operatorname{Warp}(\mathbf{F}_j))
\right),
\label{eq:temporal_fusion}
\end{equation}
where $j$ indexes the historical frames, $\operatorname{Warp}$ aligns their BEV features to the current reference frame using known poses, $\phi_m$ denotes a shared historical feature projection, $w_j$ represents spatial weights normalized over valid historical slots, $m_t$ indicates valid historical support, and $\phi_o$ is a zero-initialized residual projection.
The operator $\odot$ denotes element-wise multiplication, with spatial weights and masks broadcast across channels. This formulation preserves current observations while incorporating complementary temporal information. The enhanced BEV is decoded into base detections, which are merged with GSG recovery hypotheses.

\noindent\textbf{Object-Level Motion Refinement.}
Feature-level temporal fusion alone cannot guarantee accurate object states when historical predictions conflict with current observations. We therefore associate detections across two historical frames using spatial, appearance, geometric, and semantic compatibility. The matched states provide velocity and angular-motion estimates, which are extrapolated to the current timestamp. We assess reliability of these predictions using geometry-semantic evidence: depth agreement supports historical object locations, semantic object-presence probabilities indicate target existence, and free-space contradiction identifies forecasts inconsistent with current observations. Historical association confidence further contributes to reliability estimation, while visibility and occlusion cues condition the learned refinement.
The resulting evidence-based reliability score $R_i$ modulates a learned gate $g_i\in[0,1]$ for bounded state correction:
\begin{equation}
\begin{aligned}
g_i &= m_i\sigma(z_i^g)R_i,\\
\mathbf{x}'_i &= \mathbf{x}_i +
g_i\,\mathbf{b}\odot
\tanh(\mathbf{r}_i+\boldsymbol{\alpha}_i\odot\mathbf{d}_i),
\end{aligned}
\label{eq:evidence_refinement}
\end{equation}
where $m_i$ indicates a valid historical association, $\sigma$ is the sigmoid function, and $\mathbf{x}_i=(p_{x,i},p_{y,i},\theta_i,v_{x,i},v_{y,i})^\top$ denotes the current planar object state, consisting of position, heading (yaw), and velocity.
The discrepancy $\mathbf{d}_i$ compares historical motion extrapolation with the current detection, normalized by the component-wise bounds $\mathbf{b}$. The network predicts residuals $\mathbf{r}_i$, bounded motion-prior coefficients $\boldsymbol{\alpha}_i$, and gate logit $z_i^g$. A learned moving probability modulates historical motion extrapolation when constructing $\mathbf{d}_i$.
Evidence gating suppresses corrections unsupported by observations, while the bounded update limits excessive state changes. Invalid historical associations yield zero correction. Refinement modifies only planar position, heading, and velocity, preserving object height, dimensions, categories, confidence scores, and detection count. Further details are provided in Appendix~\ref{app:egtr}.

\subsection{Joint Optimization and Tracking}
\label{sec:JOT}

GeoSem4D is optimized for base detection, missed-object recovery, temporal BEV consistency, and motion refinement. Specifically, recovery supervision includes center localization, box regression, and quality prediction, while motion supervision encourages accurate state corrections with a penalty on excessive positional changes.
For tracking, an identity head integrates object-level BEV descriptors with geometry-semantic evidence to produce discriminative embeddings  $\mathbf{z}_i$. 
A bidirectional identity-discrimination objective encourages consistent representations of the same object across frames. During inference, refined detections and identity embeddings are provided to a tracker for geometric and optional appearance-based association.
The overall training objective is
\begin{equation}
\mathcal{L}
=
\mathcal{L}_{\mathrm{det}}
+\lambda_{\mathrm{bev}}\mathcal{L}_{\mathrm{bev}}
+\lambda_{\mathrm{mot}}\mathcal{L}_{\mathrm{motion}}
+\lambda_{\mathrm{id}}\mathcal{L}_{\mathrm{id}},
\label{eq:overall_loss}
\end{equation}
where $\mathcal{L}_{\mathrm{det}}$ supervises base detection and missed-object recovery, $\mathcal{L}_{\mathrm{bev}}$ encourages temporal BEV consistency, $\mathcal{L}_{\mathrm{motion}}$ supervises object-level state refinement, and $\mathcal{L}_{\mathrm{id}}$ learns identity-discriminative representations for tracking. The $\lambda$ coefficients balance the loss terms, with $\mathcal{L}_{\mathrm{id}}$ enabled only during tracking training.
Foundation-model encoders remain frozen, while historical features and discrete associations are treated as stop-gradient quantities. 
The trainable modules are optimized in their respective training stages.

\section{Experiments}
\label{sec:exp}

\subsection{Experimental Setup}
\paragraph{Datasets.}
We evaluate GeoSem4D on multiple datasets covering diverse multi-agent collaboration scenarios.
\textbf{UAV3D}~\cite{ye2024uav3d} is a multi-drone collaborative perception benchmark containing 1,000 scenes with five drones, each equipped with five cameras. We follow the official scene-disjoint train/validation/test split and evaluate all object categories under a unified vehicle class.
\textbf{Griffin}~\cite{wang2026griffin} focuses on heterogeneous aerial--ground collaboration, evaluating perception across different UAV altitudes, as well as randomly configured scenarios.
\textbf{V2X-Sim}~\cite{li2022v2x} is a vehicle-to-everything (V2X) collaborative perception benchmark featuring interactions among vehicles and roadside infrastructure. We follow its official scene-level data split, comprising multiple ego-vehicle queries.

\paragraph{Baselines.}
We compare GeoSem4D with various representative methods across four perception settings.
For \textit{multi-drone collaboration}, we include When2Com~\cite{liu2020when2com}, Who2Com~\cite{liu2020who2com}, V2VNet~\cite{wang2020v2vnet}, DiscoNet~\cite{li2021learning}, and UAV3D~\cite{ye2024uav3d}\footnote{For UAV3D, we adopt the best-performing upper-bound results reported from the original paper.}.
For \textit{single-drone perception}, we compare against PETR~\cite{liu2022petr}, BEVFusion~\cite{liu2023bevfusion}, and DETR3D~\cite{wang2022detr3d} to evaluate performance without inter-agent collaboration.
%
%
For \textit{multi-vehicle collaboration}, we compare against V2VNet~\cite{wang2020v2vnet}, DiscoNet~\cite{li2021learning}, and Who2Com~\cite{liu2020who2com}. Three additional reference settings are considered \cite{li2022v2x}: Lower-bound, which performs single-agent perception without collaboration; Co-lower-bound, which fuses predictions from multiple single-agent models; and Upper-bound, which adopts early fusion of raw point clouds from collaborating agents.
For \textit{aerial-ground collaboration}, we include Where2comm~\cite{hu2022where2comm}, V2X-ViT~\cite{xu2022v2x}, UniV2X~\cite{yu2025end}, CoopTrack~\cite{zhong2025cooptrack}, and Early Fusion and Late Fusion~\cite{wang2026griffin} to evaluate performance across heterogeneous agent platforms.

\paragraph{Evaluation Metrics.}
For object detection \cite{caesar2020nuscenes}, we consider metrics including mean Average Precision (mAP) based on center-distance matching, mean Average Translation Error (mATE), mean Average Scale Error (mASE), and mean Average Orientation Error (mAOE), measuring detection accuracy, localization, object size, and orientation estimation, respectively. We further adopt the benchmark-specific nuScenes Detection Score (NDS) \cite{ye2024uav3d}.
%
For multi-object tracking~\cite{weng20203d,bernardin2008evaluating,caesar2020nuscenes}, we report Average Multi-Object Tracking Accuracy (AMOTA), Average Multi-Object Tracking Precision (AMOTP), Multi-Object Tracking Accuracy (MOTA), and Multi-Object Tracking Precision (MOTP) to evaluate tracking accuracy and localization precision. Track Initialization Duration (TID) and Longest Gap Duration (LGD) further assess track initialization and temporal continuity, respectively\footnote{Detailed definitions, formulations, and interpretations of all metrics are provided in Appendix~\ref{app:metrics}.}.

\begin{figure*}[t]
  \centering
  \includegraphics[width=1\linewidth]{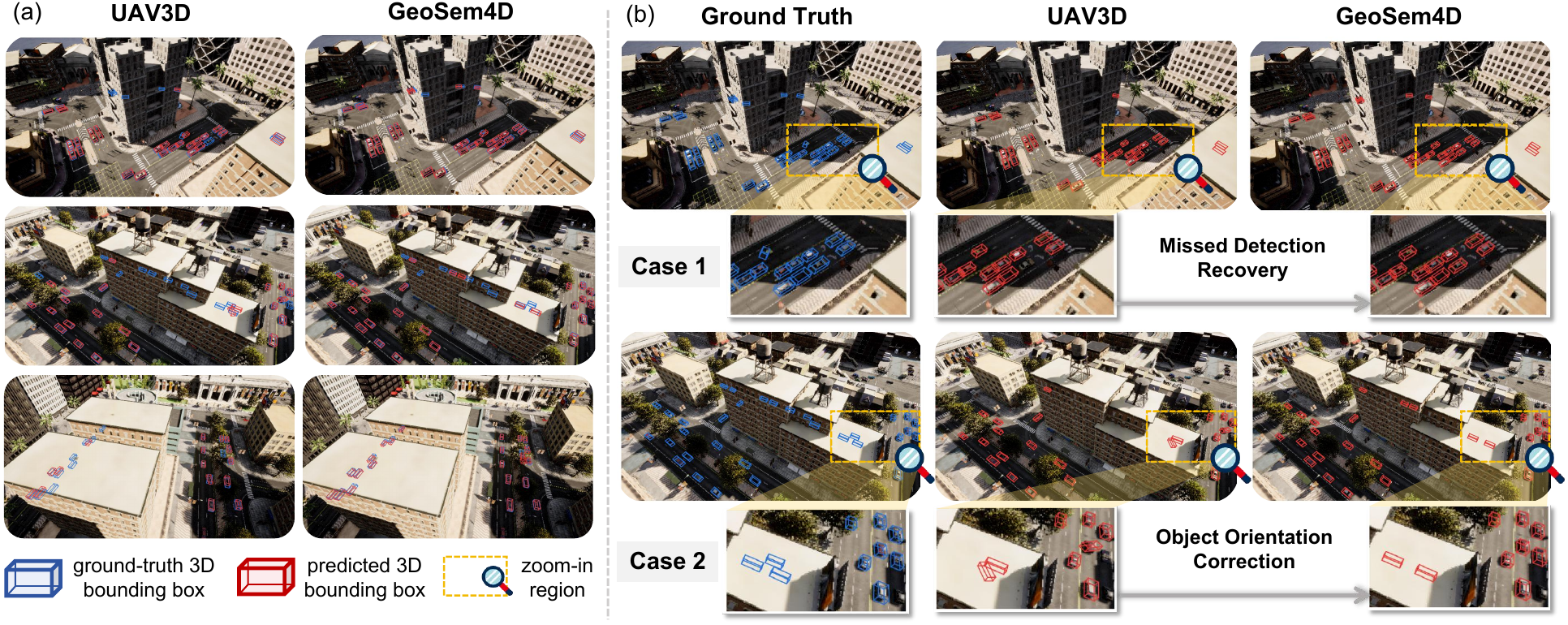}

   \caption{Qualitative results of \method compared with UAV3D. (a) Full-scene visualization of ground-truth and predicted 3D bounding boxes. (b) Representative cases on missed detection recovery and orientation correction achieved by our method.}
   \label{fig:qualitative}
\end{figure*}

\paragraph{Computation Details.}
Our primary model uses a NuImages-pretrained Swin-T backbone \cite{liu2021swin}, VGGT-1B \cite{wang2025vggt}, and Qwen3-VL-2B-Instruct \cite{bai2025qwen3vl}, with the latter two kept frozen. Training is conducted for 24 epochs on four NVIDIA RTX A6000 GPUs with a global batch size of 4. Single-UAV experiments use ResNet-50 and ResNet-101 backbones, trained for 24 epochs with batch sizes of 32 and 16, respectively. Experiments on Griffin are trained for 48  epochs with batch sizes of 64.
For V2X-Sim, we adopt a camera-only V2V setting with six calibrated cameras per vehicle, excluding roadside units. Evaluation focuses on the car class within a horizontal range of $\pm32.5$\,m. 
We distinguish camera-only from LiDAR-based baselines and select models exclusively on the validation set.

\begin{table*}[t]
\centering
\caption{\textbf{Collaborative multi-agent perception} performance on the \textbf{multi-drone} UAV3D dataset \cite{ye2024uav3d}.}
\label{tab:UAV3D-multi}
\resizebox{\textwidth}{!}{%
\begin{tabular}{lccccccccccc}
\toprule
\multirow{2}{*}{Method}
& \multicolumn{5}{c}{Object Detection Metrics}
& \multicolumn{6}{c}{Object Tracking Metrics} \\
\cmidrule(lr){2-6}
\cmidrule(lr){7-12}
& mAP$\uparrow$
& NDS$\uparrow$
& mATE$\downarrow$
& mASE$\downarrow$
& mAOE$\downarrow$
& AMOTA$\uparrow$
& AMOTP$\downarrow$
& MOTA$\uparrow$
& MOTP$\downarrow$
& TID$\downarrow$
& LGD$\downarrow$ \\
\midrule
When2Com \cite{liu2020when2com}
& 0.547 & 0.505 & 0.539 & 0.156 & 0.659
& 0.643 & 1.016 & 0.591 & 0.611 & 0.610 & 1.250 \\
Who2Com \cite{liu2020who2com}
& 0.541 & 0.594 & 0.548 & 0.150 & 0.255
& 0.645 & 1.017 & 0.597 & 0.631 & 0.600 & 1.220 \\
V2VNet \cite{wang2020v2vnet}
& 0.645 & 0.626 & 0.517 & 0.167 & 0.527
& 0.778 & 0.811 & 0.727 & 0.598 & 0.360 & 0.710 \\
DiscoNet \cite{li2021learning}
& 0.696 & 0.686 & 0.428 & 0.143 & 0.417
& 0.807 & 0.707 & 0.760 & 0.512 & 0.330 & 0.650 \\
UAV3D \cite{ye2024uav3d}
& 0.720 & 0.746 & 0.398 & 0.107 & 0.121
& 0.810 & 0.679 & 0.772 & 0.485 & 0.300 & 0.580 \\
\midrule
\rowcolor{highlightgray}
\textbf{Ours}
& \textbf{0.810} & \textbf{0.829} & \textbf{0.291}
& \textbf{0.104} & \textbf{0.039}
& \textbf{0.879} & \textbf{0.423} & \textbf{0.826}
& \textbf{0.370} & \textbf{0.241} & \textbf{0.432} \\
\bottomrule
\end{tabular}%
}
\end{table*}

\begin{table*}[t]
\centering
\caption{\textbf{Single-agent perception} performance on the UAV3D dataset \cite{ye2024uav3d}.}
\label{tab:UAV3D-single}
\resizebox{\textwidth}{!}{%
\begin{tabular}{lllccccccccccc}
\toprule
\multirow{2}{*}{Method}
& \multirow{2}{*}{Backbone}
& \multirow{2}{*}{Resolution}
& \multicolumn{5}{c}{Object Detection Metrics}
& \multicolumn{6}{c}{Object Tracking Metrics} \\
\cmidrule(lr){4-8}
\cmidrule(lr){9-14}
& & &
mAP$\uparrow$
& NDS$\uparrow$
& mATE$\downarrow$
& mASE$\downarrow$
& mAOE$\downarrow$
& AMOTA$\uparrow$
& AMOTP$\downarrow$
& MOTA$\uparrow$
& MOTP$\downarrow$
& TID$\downarrow$
& LGD$\downarrow$ \\
\midrule

\multirow{2}{*}{PETR \cite{liu2022petr}} 
& ResNet-50 & 704$\times$256
& 0.507 & 0.568 & 0.748 & 0.173 & 0.069
& 0.198 & 1.295 & 0.193 & 0.792 & 1.300 & 2.940 \\
& ResNet-50 & 800$\times$450
& 0.575 & 0.627 & 0.632 & 0.159 & 0.061
& 0.288 & 1.157 & 0.252 & 0.681 & 1.130 & 2.610 \\
\midrule

\multirow{2}{*}{BEVFusion \cite{liu2023bevfusion}}
& ResNet-50 & 704$\times$256
& 0.485 & 0.456 & 0.619 & 0.153 & 1.000
& 0.561 & 1.140 & 0.494 & 0.701 & 0.790 & 1.580 \\
& ResNet-101 & 800$\times$450
& 0.536 & 0.583 & 0.518 & 0.156 & 0.339
& 0.600 & 1.039 & 0.533 & 0.615 & 0.710 & 1.440 \\
\midrule

\multirow{2}{*}{DETR3D \cite{wang2022detr3d}}
& ResNet-50 & 704$\times$256
& 0.424 & 0.505 & 0.794 & 0.187 & 0.094
& 0.091 & 1.382 & 0.122 & 0.801 & 1.590 & 3.610 \\
& ResNet-101 & 800$\times$450
& 0.610 & 0.665 & 0.501 & 0.157 & 0.068
& 0.259 & 1.125 & 0.238 & 0.563 & 1.190 & 2.730 \\
\midrule

\rowcolor{highlightgray}
& ResNet-50 & 704$\times$256
& 0.740 & 0.697 & 0.341 & 0.153 & 0.048
& 0.782 & 0.605 & 0.716 & 0.416 & 0.399 & 0.776 \\

\rowcolor{highlightgray}
& Swin-T & 704$\times$256
& 0.756 & 0.770 & 0.323 & 0.152 & 0.048
& 0.789 & 0.586 & 0.722 & 0.406 & 0.396 & 0.744 \\

\rowcolor{highlightgray}
\multirow{-3}{*}{\cellcolor{highlightgray}\textbf{Ours}}
& ResNet-101 & 800$\times$450
& \textbf{0.769} & \textbf{0.801}
& \textbf{0.266} & \textbf{0.109} & \textbf{0.037}
& \textbf{0.808} & \textbf{0.562}
& \textbf{0.751} & \textbf{0.330}
& \textbf{0.359} & \textbf{0.696} \\
\bottomrule
\end{tabular}%
}
\end{table*}

\subsection{Quantitative Results}

\paragraph{Collaborative Detection and Tracking.}
\method consistently outperforms competing methods in both 3D detection and tracking, as shown in Tab.~\ref{tab:UAV3D-multi}. For detection, it achieves the highest mAP and NDS, surpassing UAV3D by 12.50\% and 11.13\%, respectively. It further reduces mATE, mAOE, and mASE by 26.88\%, 67.77\%, and 2.80\%, indicating improved localization, orientation, and scale estimation.
For tracking, \method achieves the best AMOTA (0.879) and MOTA (0.826), with improvements of 8.52\% and 6.99\% over the baselines, respectively. It also reduces AMOTP and MOTP by 37.70\% and 23.71\%, reflecting more accurate tracking localization, while decreasing TID and LGD by 19.67\% and 25.52\%, indicating faster track initialization and fewer prolonged interruptions. These results demonstrate improved spatial accuracy and temporal consistency in collaborative 3D perception.

\paragraph{Single-Agent Detection and Tracking.}
\method achieves strong detection and tracking performance even without cross-agent fusion, as given in Tab.~\ref{tab:UAV3D-single}. With ResNet-50 at $704\times256$ resolution, our method outperforms competing methods under the same configuration, achieving 0.740 mAP and 0.782 AMOTA. With ResNet-101, \method achieves the best results across all metrics, including 0.769 mAP and 0.801 NDS, representing absolute gains of 0.233 and 0.218 over BEVFusion~\cite{liu2023bevfusion}. It also reduces mATE, mASE, and mAOE by 48.65\%, 30.13\%, and 89.09\%, respectively.
For tracking, \method achieves 0.808 AMOTA and 0.751 MOTA, with absolute gains of 0.208 and 0.218 over BEVFusion, respectively. It further reduces AMOTP and MOTP by 45.91\% and 46.34\%, while decreasing TID and LGD by 49.44\% and 51.67\%, indicating more accurate localization, faster track initialization, and shorter tracking interruptions. These results demonstrate the effectiveness of geometry-semantic grounding and temporal refinement even without inter-agent collaboration.

\subsection{Qualitative Results}

This section visualizes the 3D detection results of GeoSem4D. As shown in Fig.~\ref{fig:qualitative}(a), GeoSem4D produces more complete detections with improved spatial alignment, particularly in crowded and partially occluded regions.
Two more detailed comparisons are given: 
\textit{(1) Missed-Object Recovery.}
In Case 1 of Fig.~\ref{fig:qualitative}(b), GeoSem4D successfully recovers multiple closely spaced vehicles missed by UAV3D, with bounding boxes closely matching the ground truth. This highlights the effectiveness of geometry-semantic grounding in recovering overlooked objects.
\textit{(2) Orientation Correction.}
In Case 2, GeoSem4D corrects inaccurate vehicle orientations predicted by UAV3D, yielding bounding boxes better aligned with the ground truth. This illustrates the benefit of evidence-guided temporal refinement in improving object state estimation.
More qualitative results can be found in Appendix \ref{app:qual_res}.





\subsection{Cross-Scenario Evaluation}
\begin{figure}
    \centering
    \includegraphics[width=0.8\linewidth]{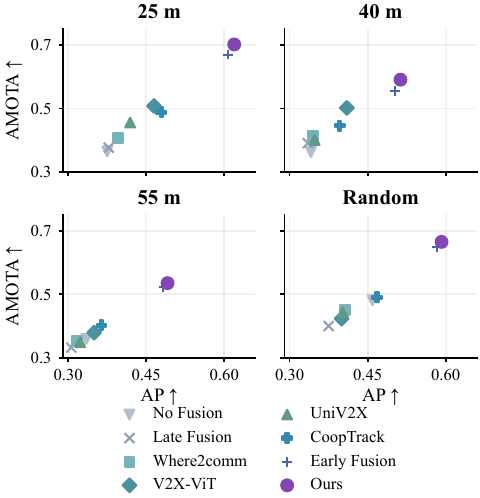}
    \caption{\textbf{Collaborative multi-agent perception} performance on the \textbf{aerial-ground} Griffin dataset \cite{wang2026griffin} with different drone observation altitudes.}
    \label{fig:Griffin}
    \vspace{-0.5cm}
\end{figure}

\begin{figure}
    \centering
    \includegraphics[width=0.85\linewidth]{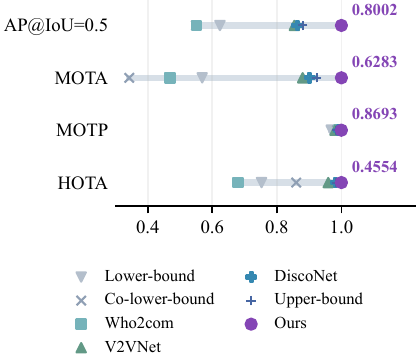}
    \caption{\textbf{Collaborative multi-agent perception} performance on the \textbf{multi-vehicle} V2X-Sim dataset \cite{li2022v2x}.}
    \label{fig:v2x}
    \vspace{-0.5cm}
\end{figure}

To assess the applicability of GeoSem4D beyond multi-drone collaboration, we further evaluate it in aerial-ground and multi-vehicle settings, as shown in Figs.~\ref{fig:Griffin} and~\ref{fig:v2x}.

\noindent\textbf{Aerial-Ground Collaboration.}
On Griffin, GeoSem4D consistently achieves the highest detection AP and tracking AMOTA across all four configurations with different drone observation altitudes (25 m, 40 m, 55 m, and random), outperforming existing collaborative methods under varying spatial arrangements. These results demonstrate its effectiveness in heterogeneous aerial-ground perception.

\noindent\textbf{Multi-Vehicle Collaboration.}
On V2X-Sim, GeoSem4D achieves an AP@IoU=0.5\footnote{AP@IoU=0.5 measures the Average Precision at an Intersection-over-Union (IoU) threshold of $0.5$, evaluating detection and localization performance under a moderate overlap criterion.} of 0.8, MOTA of 0.63, MOTP of 0.87, and HOTA\footnote{Higher Order Tracking Accuracy (HOTA)~\cite{luiten2021hota} jointly evaluates detection and association quality.} of 0.46. Despite relying exclusively on camera observations, our method outperforms the LiDAR-based early-fusion reference (upper-bound) in detection AP and MOTA, while achieving competitive MOTP and HOTA. These results highlight the effectiveness of geometry-semantic grounding and temporal refinement across sensing modalities and collaborative scenarios.

\begin{table*}[t]
\centering
\caption{Ablation study of geometric evidence, semantic evidence,
and temporal refinement in GeoSem4D on UAV3D.}
\label{tab:ablation}
\small
\setlength{\tabcolsep}{5pt}
\resizebox{\textwidth}{!}{%
\begin{tabular}{lccccccccccc}
\toprule
\multirow{2}{*}{Configurations}
& \multicolumn{5}{c}{Object Detection Metrics}
& \multicolumn{6}{c}{Object Tracking Metrics} \\
\cmidrule(lr){2-6}
\cmidrule(lr){7-12}
& mAP$\uparrow$
& NDS$\uparrow$
& mATE$\downarrow$
& mASE$\downarrow$
& mAOE$\downarrow$
& AMOTA$\uparrow$
& AMOTP$\downarrow$
& MOTA$\uparrow$
& MOTP$\downarrow$
& TID$\downarrow$
& LGD$\downarrow$ \\
\midrule

Baseline: Camera-BEV \cite{liu2023bevfusion}
& 0.703 & 0.728 & 0.421 & 0.108 & 0.146
& 0.798 & 0.679 & 0.757 & 0.505 & 0.326 & 0.645 \\

w/ Geometric Evidence
& 0.758 & 0.791 & 0.326 & 0.106 & 0.089
& 0.847 & 0.508 & 0.808 & 0.409 & 0.278 & 0.517 \\

w/ Semantic Evidence
& 0.751 & 0.780 & 0.355 & 0.106 & 0.117
& 0.838 & 0.559 & 0.794 & 0.424 & 0.299 & 0.556 \\

w/ Temporal Refinement
& 0.742 & 0.767 & 0.378 & 0.107 & 0.116
& 0.827 & 0.603 & 0.784 & 0.457 & 0.288 & 0.552 \\

\rowcolor{highlightgray}
Full: \method
& \textbf{0.810} & \textbf{0.829} & \textbf{0.291}
& \textbf{0.104} & \textbf{0.039}
& \textbf{0.879} & \textbf{0.423} & \textbf{0.826}
& \textbf{0.370} & \textbf{0.241} & \textbf{0.432} \\

\bottomrule
\end{tabular}
}
\end{table*}

\subsection{Ablation Study}


We conduct ablation experiments on UAV3D to assess the contributions of geometric evidence, semantic evidence, and temporal refinement. As shown in Tab.~\ref{tab:ablation}, each component improves detection and tracking performance over the baseline camera-BEV pipeline.

\noindent\textbf{Individual Contributions.}
Geometric evidence yields the largest individual gains, improving mAP and NDS by 7.8\% and 8.7\%, while reducing mATE and mAOE by 22.6\% and 39.0\%, respectively. Semantic evidence improves mAP and NDS by 6.8\% and 7.1\%, respectively, demonstrating the benefits of semantic guidance. Temporal refinement primarily enhances motion estimation and tracking, reducing mAOE by 20.5\% and improving AMOTA by 3.6\%.

\noindent\textbf{Full Framework.}
GeoSem4D achieves the best performance across all metrics, improving mAP, NDS, and AMOTA by 15.2\%, 13.9\%, and 10.2\%, respectively, while reducing mATE and mAOE by 30.9\% and 73.3\% compared with the baseline. These results highlight the complementary benefits of the key designed modules, geometry-semantic grounding and temporal refinement, for accurate and consistent collaborative perception.

\section{Conclusion}
\label{sec:conclusion}

This paper presents GeoSem4D, an evidence-guided framework for collaborative detection and tracking. Moving beyond conventional feature augmentation, GeoSem4D exploits geometry-semantic evidence to guide two complementary decisions: where to recover missing objects and when to trust historical motion predictions. Specifically, Geometry-Semantic Grounding enables targeted object recovery through calibrated geometric and semantic priors, while Evidence-Gated Temporal Refinement assesses motion reliability against observational evidence to guide bounded state corrections. Experiments show consistent improvements of \method in detection and tracking across diverse multi-agent collaboration scenarios. These findings highlight the value of geometry-semantic evidence not merely for enriching perceptual representations, but for guiding reliable spatial and temporal decisions in collaborative multi-agent perception.


\section*{LLM Usage Statement}

GPT-6 Astra was used to assist with English language editing,
code implementation, and figure preparation. No LLMs or
generative AI tools were used to formulate research ideas,
hypotheses, scientific claims, or conclusions, or to create,
annotate, or synthesize datasets. All AI-assisted outputs
were independently reviewed and verified by the authors,
who take full responsibility for the content of this paper.
{
    \small
    \bibliographystyle{ieeenat_fullname}
    \bibliography{references, references_add}
}


\appendix
\algrenewcommand\algorithmicrequire{\textbf{Input:}}
\algrenewcommand\algorithmicensure{\textbf{Output:}}

\setcounter{equation}{0}
\renewcommand{\theequation}{S\arabic{equation}}

\section{Datasets}
\label{app:datasets}

We provide additional details on the datasets used to evaluate GeoSem4D across diverse multi-agent collaboration scenarios.

\begin{itemize}
    \item \textbf{UAV3D~\cite{ye2024uav3d}} is a multi-drone 3D detection and tracking benchmark containing 1,000 scenes with 20 timestamps each. Each scene involves five drones equipped with five cameras per agent. We follow the official scene-disjoint split of 700/150/150 scenes for training, validation, and testing, respectively, and map all object categories to a unified vehicle class.

    \item \textbf{CoPerception-UAVs~\cite{hu2022where2comm}} is a synthetic collaborative perception dataset generated using CARLA and AirSim. It provides synchronized multi-view observations from drones under varying flight altitudes, formations, and viewpoints, with annotated vehicle bounding boxes for collaborative 3D detection.

    \item \textbf{V2X-Sim~\cite{li2022v2x}} is a V2X collaborative perception benchmark providing synchronized multi-agent observations and 3D object annotations. We follow its official scene-level split with multiple ego-vehicle queries. Our experiments adopt a camera-only V2V setting with six calibrated cameras per vehicle, excluding roadside units.

    \item \textbf{Griffin~\cite{wang2026griffin}} is a heterogeneous aerial--ground collaborative perception benchmark featuring drones and ground vehicles. It provides complementary cross-platform observations and 3D object annotations. We evaluate GeoSem4D under different drone altitudes and randomly configured scenarios to assess heterogeneous collaborative perception.
\end{itemize}

\section{Baselines}
\label{app:baselines}

We provide additional details on the representative baselines used in our experiments. These methods cover communication-aware collaborative perception, intermediate feature fusion, camera-based 3D detection, and heterogeneous cooperative perception and tracking.

\begin{itemize}
    \item \textbf{When2Com~\cite{liu2020when2com}} introduces a learnable communication mechanism that determines when agents should exchange information. It constructs sparse communication graphs through a handshake-based protocol and employs attention to aggregate features from selected collaborators, reducing unnecessary communication.

    \item \textbf{Who2Com~\cite{liu2020who2com}} learns to identify informative collaborators through a query-key communication mechanism. It selects relevant agents based on learned compatibility scores and integrates their features to enhance perception under limited communication resources.

    \item \textbf{DiscoNet~\cite{li2021learning}} adopts a teacher-student distillation framework for collaborative perception. A teacher network aggregates multi-agent information, while a student network learns effective intermediate feature fusion through knowledge distillation, improving collaborative representations.

    \item \textbf{UAV3D~\cite{ye2024uav3d}} establishes a benchmark with representative collaborative perception baselines. Its evaluation includes communication-based methods and an upper-bound configuration that aggregates observations from all collaborating drones. We adopt the best-performing upper-bound results reported in the original paper as a reference.

    \item \textbf{V2VNet~\cite{wang2020v2vnet}} enables collaborative perception through intermediate feature exchange among connected vehicles. It spatially aligns features from different agents and performs iterative message passing using convolutional recurrent networks to aggregate complementary observations.

    \item \textbf{PETR~\cite{liu2022petr}} is a camera-based 3D object detector that introduces 3D position embeddings to transform multi-view image features into position-aware representations. A transformer decoder uses object queries to predict 3D bounding boxes directly from these representations.

    \item \textbf{BEVFusion~\cite{liu2023bevfusion}} provides a unified bird's-eye-view (BEV) representation for 3D perception. It transforms multi-view image features into BEV space and supports geometric feature aggregation for object detection. We use its camera-based configuration for single-drone comparisons.

    \item \textbf{DETR3D~\cite{wang2022detr3d}} extends transformer-based detection to multi-view 3D perception. It projects learned 3D object queries onto calibrated camera views to sample image features and iteratively refines object predictions without explicitly constructing dense depth maps.

    \item \textbf{Where2comm~\cite{hu2022where2comm}} introduces spatial confidence maps to identify informative regions for inter-agent communication. It selectively transmits spatially sparse features and employs confidence-aware fusion to improve collaborative perception while reducing communication overhead.

    \item \textbf{V2X-ViT~\cite{xu2022v2x}} introduces a vision transformer for heterogeneous collaborative perception. It employs agent-aware attention to aggregate information from different sensing platforms and incorporates spatial encoding to account for geometric relationships and spatial misalignment.

    \item \textbf{UniV2X~\cite{yu2025end}} presents an end-to-end cooperative autonomous driving framework that integrates perception and planning. It exchanges compact agent-level representations and supports cooperative tracking, mapping, occupancy prediction, and planning through unified instance-based representations.

    \item \textbf{CoopTrack~\cite{zhong2025cooptrack}} proposes an end-to-end cooperative 3D multi-object tracking framework based on sparse instance-level communication. It extracts semantic and motion features and performs learnable cross-agent association and aggregation, enabling collaborative tracking with reduced communication costs.
\end{itemize}

\section{Evaluation Metrics}
\label{app:metrics}

We evaluate GeoSem4D using standard metrics for 3D object detection and multi-object tracking, as summarized in Table~\ref{tab:metric_definitions}.

\noindent\textbf{3D Object Detection.}
We adopt mean Average Precision (mAP) and the UAV3D-specific nuScenes Detection Score (NDS)~\cite{ye2024uav3d} to evaluate overall detection performance. Following UAV3D, NDS combines mAP with three true-positive errors: mean Average Translation Error (mATE), mean Average Scale Error (mASE), and mean Average Orientation Error (mAOE), measuring localization, object dimensions, and orientation accuracy, respectively. We also report AP@0.5 to assess detection performance at an intersection-over-union (IoU) threshold of 0.5 for the evaluation on the CoPerception-UAVs dataset.

\noindent\textbf{Multi-Object Tracking.}
We use Average Multi-Object Tracking Accuracy (AMOTA) and Precision (AMOTP), together with Multi-Object Tracking Accuracy (MOTA) and Precision (MOTP), to evaluate tracking accuracy and localization quality. Notably, MOTP follows benchmark-specific definitions: UAV3D measures the mean ground-plane center distance of matched objects (lower is better), whereas V2X-Sim measures their mean BEV IoU (higher is better). Track Initialization Duration (TID) and Longest Gap Duration (LGD) measure initialization delay and tracking continuity, respectively. Higher Order Tracking Accuracy (HOTA) further evaluates detection and association quality jointly across localization thresholds.

\begin{table*}[t]
\centering
\caption{\textbf{Definitions of evaluation metrics for 3D object detection and tracking.}
$\uparrow$ and $\downarrow$ indicate that higher and lower values are better, respectively.}
\label{tab:metric_definitions}

\footnotesize
\renewcommand{\arraystretch}{1.5}
\setlength{\tabcolsep}{3pt}

\begin{tabularx}{\textwidth}{
    >{\raggedright\arraybackslash}p{1.0cm}
    >{\centering\arraybackslash}p{1.25cm}
    >{\raggedright\arraybackslash}p{3.0cm}
    >{\raggedright\arraybackslash}X
    >{\centering\arraybackslash}p{3.7cm}
    >{\raggedright\arraybackslash}p{2.55cm}
}
\toprule
\textbf{Task} &
\textbf{Metric} &
\textbf{Full Name} &
\textbf{Metric Interpretation} &
\textbf{Calculation Formula} &
\textbf{Evaluated Capability} \\
\midrule

\multirow{8.2}{*}{Detection}

& mAP $\uparrow$
& Mean Average Precision~\cite{caesar2020nuscenes}
& Mean detection precision across object classes and center-distance thresholds.
& $\displaystyle
\frac{1}{|\mathcal C||\mathcal D|}
\sum_{c\in\mathcal C}\sum_{d\in\mathcal D} AP_{c,d}$
& Object detection accuracy. \\

& NDS $\uparrow$
& nuScenes Detection Score~\cite{ye2024uav3d}
& UAV3D-specific detection score combining mAP
and three true-positive errors.
& $\displaystyle
\frac{5\,\mathrm{mAP}+
\sum_{e\in\mathcal E}(1-\min(1,e))}{8}$
& Overall 3D detection quality. \\

& mATE $\downarrow$
& Mean Average Translation Error~\cite{caesar2020nuscenes}
& Mean ground-plane center translation error.
& $\displaystyle
\frac{1}{|\mathcal C|}
\sum_{c\in\mathcal C}\overline{\mathrm{ATE}}_c$
& 3D object localization precision. \\

& mASE $\downarrow$
& Mean Average Scale Error~\cite{caesar2020nuscenes}
& Mean 3D bounding-box scale error after alignment.
& $\displaystyle
\frac{1}{|\mathcal C|}
\sum_{c\in\mathcal C}\overline{\mathrm{ASE}}_c$
& Object dimension estimation. \\

& mAOE $\downarrow$
& Mean Average Orientation Error~\cite{caesar2020nuscenes}
& Mean angular deviation between predicted and ground-truth orientations.
& $\displaystyle
\frac{1}{|\mathcal C|}
\sum_{c\in\mathcal C}\overline{\mathrm{AOE}}_c$
& Object orientation estimation. \\

& AP@0.5 $\uparrow$
& Average Precision at IoU = 0.5~\cite{everingham2010pascal}
& Measures detection precision and recall at an IoU threshold of 0.5.
& $\int_0^1 P_{\mathrm{interp}}(r)\,dr$
& Object detection and localization accuracy. \\

\midrule

\multirow{9.5}{*}{Tracking}

& AMOTA $\uparrow$
& Average Multi-Object Tracking Accuracy~\cite{weng20203d}
& Recall-averaged normalized tracking accuracy.
& $\displaystyle
\frac{1}{|\mathcal R|}
\sum_{r\in\mathcal R}\mathrm{MOTAR}(r)$
& Overall tracking reliability. \\

& AMOTP $\downarrow$
& Average Multi-Object Tracking Precision~\cite{ye2024uav3d}
& Mean tracking localization error across recall levels.
& $\displaystyle
\frac{1}{|\mathcal R|}
\sum_{r\in\mathcal R}\mathrm{MOTP}(r)$
& Tracking localization precision. \\

& MOTA $\uparrow$
& Multi-Object Tracking Accuracy~\cite{bernardin2008evaluating}
& Tracking accuracy for false positives, false negatives, and identity switches.
& $\displaystyle
1-\frac{FN+FP+IDS}{GT}$
& Detection and association reliability. \\

& MOTP $\downarrow/\uparrow$
& Multi-Object Tracking Precision~\cite{bernardin2008evaluating}
& Mean localization error (UAV3D, $\downarrow$) or BEV IoU (V2X-Sim, $\uparrow$) of matched tracked objects.
& $\displaystyle
\frac{\sum_t\sum_{i\in\mathcal M_t}s_{i,t}}
{\sum_t|\mathcal M_t|}$
& Trajectory localization quality. \\

& TID $\downarrow$
& Average Track Initialization Duration~\cite{caesar2020nuscenes}
& Mean delay between target appearance and first successful tracking.
& $\displaystyle
\frac{1}{N}\sum_{j=1}^{N}
(t_j^{\mathrm{first}}-t_j^{\mathrm{start}})$
& Track initialization efficiency. \\

& LGD $\downarrow$
& Average Longest Gap Duration~\cite{caesar2020nuscenes}
& Mean longest continuous tracking interruption per trajectory.
& $\displaystyle
\frac{1}{N}\sum_{j=1}^{N}
\max_{g\in\mathcal G_j}|g|$
& Temporal tracking continuity. \\

& HOTA $\uparrow$
& Higher Order Tracking Accuracy~\cite{luiten2021hota}
& Jointly measures detection and association accuracy across matching thresholds.
& $\frac{1}{|\mathcal{A}|}\sum_{\alpha\in\mathcal{A}}\sqrt{\mathrm{DetA}_{\alpha}\cdot\mathrm{AssA}_{\alpha}}$
& Joint detection and association quality. \\

\bottomrule
\end{tabularx}

\vspace{3pt}
\begin{minipage}{\textwidth}
\scriptsize
\textit{Notation.}
$\mathcal C$: object classes;
$\mathcal D$: center-distance thresholds;
$\mathcal R$: recall levels; $r$: recall; $AP_{c,d}$: AP for class $c$ at distance threshold $d$; $\mathrm{MOTAR}(r)$: recall-normalized tracking accuracy;
$\mathcal E$: three detection true-positive errors
(mATE, mASE, and mAOE);
$t$: frame timestamp; $i$: matched-pair index; $\mathcal M_t$: matched tracking pairs at time $t$;

$s_{i,t}$: ground-plane center distance (UAV3D, lower is better)
or BEV IoU (V2X-Sim, higher is better) of a matched pair;
$N$: number of ground-truth trajectories;
$j$: trajectory index; $t_j^{\mathrm{first}}$ and $t_j^{\mathrm{start}}$: first match and start times; $\mathcal G_j$: unmatched intervals of trajectory $j$; $|g|$: duration of interval $g$;
$\mathcal A$: localization thresholds for HOTA;
$\mathrm{DetA}_{\alpha}$ and $\mathrm{AssA}_{\alpha}$:
detection and association accuracy at threshold $\alpha$;
$P_{\mathrm{interp}}(r)$: interpolated precision at recall $r$
under IoU threshold 0.5.
$FP$, $FN$, $IDS$, and $GT$ denote false positives,
false negatives, identity switches, and ground-truth instances.
The detection error formulas use class-wise averaged
true-positive errors.

\end{minipage}

\end{table*}

\section{Implementation Details}
\label{app:imple}

\noindent\textbf{Backbone and Training Configuration.}
Our primary UAV3D collaborative model employs a NuImages-pretrained Swin-T backbone with $704\times256$ inputs (width $\times$ height), LSS view transformation, a 0.8\,m BEV grid, and CenterHead. The model is trained for 24 epochs on four NVIDIA RTX A6000 GPUs with a global batch size of 4, using AdamW (learning rate $2\times10^{-4}$, weight decay 0.01), cyclic learning rate scheduling, gradient clipping at 35, and FP32 precision. VGGT-1B and Qwen3-VL-2B-Instruct remain frozen, with geometric and semantic features precomputed for subsequent fusion and refinement.

\noindent\textbf{Single-Drone Evaluation.}
For single-drone experiments on UAV3D, ResNet-50 and ResNet-101 use input resolutions of $704\times256$ and $800\times450$, respectively, with global batch sizes of 32 and 16. Both configurations are trained for 24 epochs.

\noindent\textbf{Cross-Dataset Evaluation.}
For Griffin, we integrate the proposed modules into the early-fusion framework and fine-tune from its released checkpoint for 48 epochs with a batch size of 64. For CoPerception-UAVs, we retain the DLA-34 detector and calibrated multi-agent feature alignment, training for 140 epochs with a batch size of 8. For V2X-Sim, we follow the official scene-level split of 80/10/10 scenes for training, validation, and testing, corresponding to 29,300/4,000/4,000 ego-vehicle queries. The camera-only V2V setting uses six calibrated cameras per vehicle without roadside units. Detection is evaluated on the car class within a horizontal range of $\pm32.5$\,m. Tracking follows the benchmark's SORT-based association protocol, with HOTA, MOTA, and MOTP reported. 

\noindent\textbf{Tracking Configuration.}
For UAV3D tracking, we use an association radius of 6.5\,m, a maximum track age of 2, and motion momentum of 0.8. Model selection and tracking hyperparameters are determined using the validation set. Dataset-specific tracking and evaluation protocols are maintained for cross-dataset experiments.

\section{Network Structure}
\label{app:network}

This section presents the network architecture of \method, including Geometry-Semantic Grounding (GSG), Evidence-Gated Temporal Refinement (EGTR), and the identity learning branch. Throughout the method, $t$ denotes the current timestamp, $t_j$ the timestamp of historical slot $j$, and $i$ the object index. The framework builds upon a shared camera-BEV detector and incorporates geometric and semantic evidence from frozen foundation models for spatial recovery and temporal refinement.

\noindent\textbf{Geometry-Semantic Grounding.}
GSG extracts geometric priors from VGGT and semantic features and object-related priors from Qwen3-VL. Geometric predictions undergo scale calibration and 3D backprojection to construct the geometric BEV representation $\mathbf G_t$, while semantic features are projected into the shared BEV space through depth-guided alignment to obtain $\mathbf S_t$. Object-center and visibility priors are projected into BEV to construct the spatial prior $\mathbf P_t$.
For context fusion, the camera-BEV feature $\mathbf F_t$ with stop-gradient $\operatorname{sg}(\cdot)$, geometric feature $\mathbf G_t$, and semantic feature $\mathbf S_t$ have 80, 6, and 128 channels, respectively. Each feature is projected to 128 channels through a $1\times1$ convolution. The projected features are concatenated with the concatenated geometric and semantic support maps $\mathbf M_t$, producing a 386-channel representation. Two $3\times3$ convolutional blocks transform this representation into the 128-channel grounded context $\mathbf U_t$.
The recovery branch takes $[\mathbf P_t,\mathbf U_t]$ as input, with 3 and 128 channels, respectively. The resulting 131-channel representation is projected to 96 channels and processed by separate heads for center heatmaps $\mathbf H_t$, box regression, and recovery quality. The decoded boxes and quality probabilities are denoted by $\mathbf B_t^{\mathrm{rec}}$ and $\mathbf Q_t$, respectively. Recovery candidates are decoded and ranked using heatmap confidence and predicted quality, followed by candidate suppression and base-preserving merging.

\noindent\textbf{Feature-Level Temporal BEV Fusion.}
EGTR incorporates historical information through residual temporal BEV fusion. The current BEV feature $\mathbf F_t$ and pose-aligned historical features are projected from 80 to 32 channels. For each valid historical slot, the projected current and historical features are concatenated with a scalar slot-age encoding, forming a 65-channel input to a $1\times1$ convolution for spatial fusion score prediction.
The scores are normalized across valid historical slots using masked softmax. The weighted historical features form a 32-channel representation, which is projected back to 80 channels. The resulting residual update is added to the current BEV feature under spatial validity masking. The fused representation $\widetilde{\mathbf F}_t$ is subsequently processed by the BEV decoder and detection head.

\noindent\textbf{Object-Level Motion Refinement.}
Following detection and missed-object recovery, EGTR refines object states using historical associations, motion forecasts, and geometry-semantic evidence. Current and historical object descriptors are projected from 256 to 64 dimensions.
The two projected descriptors are concatenated with four 8-dimensional evidence vectors and a 10-dimensional motion-prior representation, forming a 170-dimensional input. A multilayer perceptron with dimensions $170\rightarrow128\rightarrow64\rightarrow10$ predicts five state residuals $\mathbf r_i$, three group-wise motion-prior coefficient logits, a moving-probability logit $z_i^{\mathrm{move}}$, and a refinement gate logit $z_i^g$. The bounded coefficients $\boldsymbol\alpha_i$ correspond to planar position, heading, and planar velocity.
The evidence-based reliability score $R_i$ is computed from association confidence, historical depth support, semantic object presence, and free-space contradiction. This score modulates the refinement gate $g_i$, while the moving probability $\mu_i$ regulates the normalized motion-prior discrepancy $\mathbf d_i$. The resulting bounded correction refines planar position, heading, and velocity without modifying other detection attributes or the number of detections.

\noindent\textbf{Identity Learning.}
A 256-dimensional object descriptor is concatenated with an eight-dimensional geometry-semantic evidence vector to form a 264-dimensional representation. The identity head projects this representation through layers of dimensions $264\rightarrow128\rightarrow64$. The output is $\ell_2$-normalized to obtain the identity embedding $\mathbf z_i$ for identity representation learning.

\noindent\textbf{Training Strategy.}
VGGT and Qwen3-VL remain frozen throughout training. The framework adopts stage-wise optimization with detection, BEV consistency, motion refinement, and identity learning objectives. The identity objective is incorporated during tracking-oriented training.

\section{Algorithms}
\label{app:algorithm}

This section presents the algorithmic details of \method,
complementing the methodology in the main paper.
Alg.~\ref{alg:geosem4d} summarizes the overall workflow.
Alg.~\ref{alg:gsg} details Geometry-Semantic Grounding (GSG),
including geometric calibration, semantic projection, and
grounded context construction. Alg.~\ref{alg:egtr} presents
Evidence-Gated Temporal Refinement (EGTR), covering pose-aligned
BEV fusion, historical motion estimation, reliability assessment,
and bounded state correction.
Throughout the framework, foundation models remain frozen,
historical features are detached, and discrete association
operations do not propagate gradients. Only the objectives
associated with the active training stage are included in
the training loss.

\noindent\textbf{Notations.}
Let $t$, $s$, and $i$ denote the current timestamp, an arbitrary
timestamp, and an object index, respectively.
$\mathcal D_s$, $\mathcal I_s$, $\mathcal E_s$, and $\mathcal B_s$
denote the observations, multi-view images, geometry-semantic
evidence context, and detection set at timestamp $s$.
The superscripts $\mathrm{base}$ and $\mathrm{rec}$ distinguish
base and recovery detections, with $\mathbf B_t^{\mathrm{rec}}$
denoting the decoded recovery box predictions in Main Eq.~(2)
and $\mathcal B_t^{\mathrm{rec}}$ the retained recovery set.
$\mathcal B'_t$ denotes the refined detection set.
$\mathbf f_{s,i}$ and $\mathbf e_{s,i}$ are the pre-refinement
BEV descriptor and evidence vector of object $i$, collected in
$\mathbf f_s$ and $\mathbf e_s$, respectively, while
$\mathbf Z_s$ contains the corresponding $\ell_2$-normalized
identity embeddings.
Historical slots $j\in\{1,2\}$ satisfy $t_1<t_2<t$, with
frame availability $v_j^{\mathrm{frm}}\in\{0,1\}$.
$\mathbf T_{t\to t_j}$ maps current-frame coordinates into
historical frame $t_j$ for feature warping, while its inverse
aligns native-frame detections $\mathcal B_{t_j}^{\mathrm{nat}}$
to obtain $\mathcal B_{t_j}$.
In Alg.~\ref{alg:gsg}, $(\widehat{\mathbf D}_s,\mathbf D_s)$
and $(\mathbf C_s,\widetilde{\mathbf C}_s)$ denote the raw/calibrated
depth and raw/compressed confidence maps, respectively.
$\mathbf V_s$ denotes the semantic features, and
$\mathbf M_s^{\mathrm{geo}}$ and $\mathbf M_s^{\mathrm{sem}}$
are the geometric and semantic support maps.
In Alg.~\ref{alg:egtr}, $\phi_q$ and $\phi_a$ denote the current
BEV projection and spatial scoring convolution, respectively.
$\overline{\mathbf F}_{t_j}$ is the warped historical BEV feature,
$\mathbf Q_t^{\mathrm{bev}}$ and $\mathbf K_j$ are the projected
current and historical features, and $\mathbf M_t^{\mathrm{bev}}$
is the aggregated historical representation.
$\eta_j=(3-j)/2$ encodes temporal slot order, $a_j$ is the
spatial fusion logit, and $v_j^{\mathrm{grid}}$ and $v_j$
are the in-bounds and combined validity masks.
For motion refinement, $\mathbf e_i^{\mathrm{fore}}$ denotes
the evidence sampled at the forecast state.
$(z_i^p,z_i^\theta,z_i^v)$ are the motion-prior coefficient
logits for position, orientation, and velocity, while
$\mu_i=\sigma(z_i^{\mathrm{move}})$ denotes the learned moving
probability. The coefficient $\epsilon$ provides a lower bound
for individual depth and semantic reliability factors.

\begin{algorithm}[t]
\caption{GeoSem4D: Evidence-Guided Collaborative Detection and Tracking}
\label{alg:geosem4d}
\small
\begin{algorithmic}[1]

\Require Current observations $\mathcal D_t$,
historical observations $\{\mathcal D_{t_j}\}_{j=1}^{2}$,
frame availability $\{v_j^{\mathrm{frm}}\}$,
camera calibration, poses, timestamps, and cached foundation priors
\Ensure Refined detections $\mathcal B'_t$ and optional
identity embeddings $\mathbf Z_t$, or training loss $\mathcal L$

\Statex \textbf{Historical information preparation}
\For{each valid historical slot $j$ without gradients}
    \State $(\mathbf F_{t_j},\mathbf U_{t_j},\mathbf P_{t_j},
    \mathcal E_{t_j})
    \gets\Call{Grounding}{\mathcal D_{t_j}}$
    \Comment{Alg.~\ref{alg:gsg}}
    \State Decode and merge historical base and recovery
    detections to obtain $\mathcal B_{t_j}^{\mathrm{nat}}$
    \State Extract $\mathbf f_{t_j}$ and $\mathbf e_{t_j}$
    at $\mathcal B_{t_j}^{\mathrm{nat}}$
    \State Align $\mathcal B_{t_j}^{\mathrm{nat}}$
    via $\mathbf T_{t\to t_j}^{-1}$ to obtain $\mathcal B_{t_j}$
\EndFor

\Statex \textbf{Current-frame grounding and temporal fusion}
\State $(\mathbf F_t,\mathbf U_t,\mathbf P_t,\mathcal E_t)
\gets\Call{Grounding}{\mathcal D_t}$
\Comment{Alg.~\ref{alg:gsg}}
\State $(\widetilde{\mathbf F}_t,\mathcal L_{\mathrm{bev}})
\gets\Call{TemporalBEV}
{\mathbf F_t,\{\mathbf F_{t_j}\},
\{\mathbf T_{t\to t_j}\},\{v_j^{\mathrm{frm}}\}}$
\Comment{Alg.~\ref{alg:egtr}}
\State Decode $\widetilde{\mathbf F}_t$
into $\mathcal B_t^{\mathrm{base}}$

\Statex \textbf{Missed-object recovery}
\State $(\mathbf H_t,\mathbf B_t^{\mathrm{rec}},\mathbf Q_t)
\gets f_{\mathrm{rec}}([\mathbf P_t,\mathbf U_t])$
\Comment{Main Eq.~(2)}
\State Rank recovery candidates by center confidence and quality;
apply within-branch NMS and score calibration to obtain
$\mathcal B_t^{\mathrm{rec}}$
\State Append $\mathcal B_t^{\mathrm{rec}}$ to
$\mathcal B_t^{\mathrm{base}}$ without modifying base detections,
yielding $\mathcal B_t$
\State Extract $\mathbf f_t$ and $\mathbf e_t$ at $\mathcal B_t$

\Statex \textbf{Object-level refinement and identity learning}
\If{both historical slots are valid}
    \State $\mathcal B'_t\gets\Call{MotionRefine}
    {\mathcal B_t,\mathbf f_t,\mathbf e_t,
    \{\mathcal B_{t_j},\mathbf f_{t_j},\mathbf e_{t_j}\},
    \{t-t_j\},\mathcal E_t}$
    \Comment{Alg.~\ref{alg:egtr}}
\Else
    \State $\mathcal B'_t\gets\mathcal B_t$
\EndIf
\If{identity embeddings are required}
    \State $\mathbf Z_t\gets
    \Call{IdentityHead}{\mathbf f_t,\mathbf e_t}$
    \If{tracking training}
        \State $\mathbf Z_{t_j}\gets
        \Call{IdentityHead}{\mathbf f_{t_j},\mathbf e_{t_j}}$
        for valid $j$
    \EndIf
\EndIf

\If{training}
    \State Compute active training objectives,
setting inactive losses to zero
    \State \Return $\mathcal L_{\mathrm{det}}
    +\lambda_{\mathrm{bev}}\mathcal L_{\mathrm{bev}}
    +\lambda_{\mathrm{mot}}\mathcal L_{\mathrm{motion}}
    +\lambda_{\mathrm{id}}\mathcal L_{\mathrm{id}}$
    \Comment{Main Eq.~(5)}
\Else
    \State \Return $\mathcal B'_t$ and optional $\mathbf Z_t$
    in corresponding object order
\EndIf

\end{algorithmic}
\end{algorithm}

\begin{algorithm}[t]
\caption{Geometry-Semantic Grounding (GSG)}
\label{alg:gsg}
\small
\begin{algorithmic}[1]

\Require Observations $\mathcal D_s$ with images $\mathcal I_s$,
camera calibration, and cached foundation priors
\Ensure Camera BEV $\mathbf F_s$, grounded context $\mathbf U_s$,
center-prior map $\mathbf P_s$, and evidence context $\mathcal E_s$

\Function{Grounding}{$\mathcal D_s$}
    \State Construct camera BEV $\mathbf F_s$ from $\mathcal I_s$
    \State Retrieve VGGT depth and confidence
    $(\widehat{\mathbf D}_s,\mathbf C_s)$,
    Qwen3-VL semantic features $\mathbf V_s$, and object priors
    \State Calibrate $\widehat{\mathbf D}_s$ under a local
    ground-plane assumption to obtain $\mathbf D_s$;
    compress $\mathbf C_s$ to $\widetilde{\mathbf C}_s$
    \State Back-project and aggregate
    $(\mathbf D_s,\widetilde{\mathbf C}_s)$
    into $(\mathbf G_s,\mathbf M_s^{\mathrm{geo}})$
    \State Project $\mathbf V_s$ using calibrated geometry
    into $(\mathbf S_s,\mathbf M_s^{\mathrm{sem}})$
    \State $\mathbf M_s\gets
    [\mathbf M_s^{\mathrm{geo}},\mathbf M_s^{\mathrm{sem}}]$
    \State $\mathbf U_s\gets
    \phi([\phi_f(\operatorname{sg}(\mathbf F_s)),
    \phi_g(\mathbf G_s),
    \phi_s(\mathbf S_s),\mathbf M_s])$
    \Comment{Main Eq.~(1)}
    \State Project center and visibility priors into BEV using
    calibrated camera rays and a nominal vehicle-center plane
    to obtain $\mathbf P_s$
    \State Construct $\mathcal E_s$ from calibrated depth,
    confidence, object priors, and camera calibration
    \State \Return $\mathbf F_s,\mathbf U_s,\mathbf P_s,\mathcal E_s$
\EndFunction

\end{algorithmic}
\end{algorithm}


\begin{algorithm}[t]
\caption{Evidence-Gated Temporal Refinement (EGTR)}
\label{alg:egtr}
\small
\begin{algorithmic}[1]

\Function{TemporalBEV}{$\mathbf F_t,\{\mathbf F_{t_j}\},
\{\mathbf T_{t\to t_j}\},\{v_j^{\mathrm{frm}}\}$}
    \State $\mathbf Q_t^{\mathrm{bev}}\gets\phi_q(\mathbf F_t)$
    \For{each valid historical slot $j$}
        \State Obtain warped feature $\overline{\mathbf F}_{t_j}$
        and in-bounds mask $v_j^{\mathrm{grid}}$ via
        $\operatorname{Warp}(\operatorname{sg}(\mathbf F_{t_j}),
        \mathbf T_{t\to t_j})$
        \State $\mathbf K_j\gets\phi_m(\overline{\mathbf F}_{t_j})$
        \State $a_j\gets
        \phi_a([\mathbf Q_t^{\mathrm{bev}},\mathbf K_j,\eta_j])$
        \State $v_j\gets v_j^{\mathrm{grid}}\land v_j^{\mathrm{frm}}$
    \EndFor
    \State Set $v_j=0$ for unavailable historical slots
    \State Obtain spatial weights $w_j$ via masked softmax
    over valid historical slots
    \State $m_t\gets\max_j v_j$;
    $\mathbf M_t^{\mathrm{bev}}\gets
    \sum_{j:\,v_j^{\mathrm{frm}}=1}w_j\odot\mathbf K_j$
    \State $\widetilde{\mathbf F}_t\gets
    \mathbf F_t+m_t\odot\phi_o(\mathbf M_t^{\mathrm{bev}})$
    \Comment{Main Eq.~(3)}
    \State Compute $\mathcal L_{\mathrm{bev}}$ via masked Smooth L1
    between $\mathbf Q_t^{\mathrm{bev}}$ and
    $\operatorname{sg}(\mathbf M_t^{\mathrm{bev}})$
    \State \Return $\widetilde{\mathbf F}_t,\mathcal L_{\mathrm{bev}}$
\EndFunction


\Function{MotionRefine}{$\mathcal B_t,\mathbf f_t,\mathbf e_t,
\{\mathcal B_{t_j},\mathbf f_{t_j},\mathbf e_{t_j}\},
\{t-t_j\},\mathcal E_t$}
    \State Associate historical detections across $t_1,t_2$
    \State Estimate planar and angular velocities using $t_2-t_1$
    \State Extrapolate historical states over $t-t_2$
    and match forecasts to $\mathcal B_t$
    \State $\mathcal B'_t\gets\mathcal B_t$
    \For{each valid matched detection $i$}
        \State Obtain association confidence $q_i^{\mathrm{assoc}}$,
        validity $m_i$, and matched historical evidence
        \State Sample forecast evidence $\mathbf e_i^{\mathrm{fore}}$
        from $\mathcal E_t$
        \State Compute depth agreement $H_i$, semantic
        object-presence support $V_i$, and free-space
        contradiction $C_i$
        \State $R_i\gets q_i^{\mathrm{assoc}}
        \bigl(\epsilon+(1-\epsilon)H_i\bigr)
        \bigl(\epsilon+(1-\epsilon)V_i\bigr)(1-C_i)$
        \State Predict $\mathbf r_i,(z_i^p,z_i^\theta,z_i^v),
        z_i^{\mathrm{move}},z_i^g$ from object descriptors,
        evidence, and motion priors
        \State $\boldsymbol\alpha_i\gets
        \tanh((z_i^p,z_i^p,z_i^\theta,z_i^v,z_i^v)^\top)$
        \State $\mu_i\gets\sigma(z_i^{\mathrm{move}})$;
        construct normalized motion discrepancy $\mathbf d_i$
        using $\mu_i$
        \State $g_i\gets m_i\sigma(z_i^g)R_i$
        \State $\mathbf x'_i\gets\mathbf x_i+
        g_i\,\mathbf b\odot
        \tanh(\mathbf r_i+\boldsymbol\alpha_i\odot\mathbf d_i)$
        \Comment{Main Eq.~(4)}
        \State Update the planar state in $\mathcal B'_t$
        while preserving other attributes and object order
    \EndFor
    \State \Return $\mathcal B'_t$
\EndFunction

\end{algorithmic}
\end{algorithm}

\section{Details of GeoSem4D}
\label{app:geosem4d}

This section presents additional methodological details of
\method, including geometry-semantic grounding,
evidence-gated temporal refinement, and joint optimization.

\subsection{Geometry-Semantic Grounding}
\label{app:gsg}

\paragraph{Geometry-Semantic BEV Construction.}
We employ frozen VGGT~\cite{wang2025vggt} and
Qwen3-VL~\cite{bai2025qwen3vl} to extract geometric and
semantic priors, respectively.
VGGT provides depth and confidence maps, while Qwen3-VL
provides semantic features and object-center and visibility cues.
Predicted depth is calibrated under a local ground-plane
assumption and back-projected into 3D using camera intrinsics
and extrinsics. Confidence-weighted BEV aggregation produces
the geometric representation $\mathbf G_t$.
Semantic features are projected through the calibrated
geometry to obtain $\mathbf S_t$.
The geometric and semantic support maps
$\mathbf M_t^{\mathrm{geo}}$ and $\mathbf M_t^{\mathrm{sem}}$
are concatenated into
$\mathbf M_t=[\mathbf M_t^{\mathrm{geo}},
\mathbf M_t^{\mathrm{sem}}]$.
Learnable projections $\phi_f$, $\phi_g$, and $\phi_s$
transform $\operatorname{sg}(\mathbf F_t)$, $\mathbf G_t$,
and $\mathbf S_t$, respectively, which are fused with
$\mathbf M_t$ to construct the geometry-semantic context
$\mathbf U_t$ following Main Eq.~(1).

\paragraph{Center-Prior Projection and Recovery.}
Object-center and visibility priors are projected into
the BEV grid using calibrated camera rays and a nominal
vehicle-center plane, yielding the three-channel
center-prior map $\mathbf P_t$.
The recovery head $f_{\mathrm{rec}}$ takes
$[\mathbf P_t,\mathbf U_t]$ as input and predicts center
heatmaps $\mathbf H_t$, decoded 3D bounding boxes
$\mathbf B_t^{\mathrm{rec}}$, and recovery quality
probabilities $\mathbf Q_t$, following Main Eq.~(2).

\paragraph{Missed-Object Supervision.}
Base candidates with confidence scores of at least $0.1$
are filtered using class-aware circle NMS.
A ground-truth object is considered covered if a same-class
base candidate lies within $0.5\,\mathrm{m}$ of its center.
The remaining objects provide recovery supervision.
Recovery quality is evaluated across center-distance
thresholds (in meters):
\begin{equation}
\mathcal T_{\mathrm{rec}}=\{0.5,1.0,2.0,4.0\}.
\end{equation}
For each threshold $\delta\in\mathcal T_{\mathrm{rec}}$,
base predictions are greedily matched to unmatched
same-class ground-truth objects in descending confidence order.
For each threshold $\delta\in\mathcal T_{\mathrm{rec}}$,
base predictions are greedily matched to unmatched
same-class ground-truth objects within center distance
$\delta$ in descending confidence order. Its quality target is
\begin{equation}
q_k^*=
\frac{1}{|\mathcal T_{\mathrm{rec}}|}
\sum_{\delta\in\mathcal T_{\mathrm{rec}}}u_k(\delta).
\label{eq:app_recovery_quality}
\end{equation}
Quality logits are supervised using soft-target binary
cross-entropy with positive weighting.

\paragraph{Recovery Inference.}
Recovery candidates are ranked according to
\begin{equation}
s_k^{\mathrm{rec}}=
s_k^{\mathrm{center}}q_k,
\end{equation}
where $s_k^{\mathrm{center}}$ and $q_k$ denote center
confidence and recovery quality obtained from
$\mathbf H_t$ and $\mathbf Q_t$, respectively.
Class-aware rotated NMS with an IoU threshold of $0.2$
and score calibration produce the retained recovery set
$\mathcal B_t^{\mathrm{rec}}$.
The base and recovery detections are merged into
$\mathcal B_t=\mathcal B_t^{\mathrm{base}}
\cup\mathcal B_t^{\mathrm{rec}}$.

\subsection{Evidence-Gated Temporal Refinement}
\label{app:egtr}

\paragraph{Pose-Aligned Temporal BEV Fusion.}
Historical BEV representations at timestamps $t_1<t_2<t$
are aligned to the current reference frame using known poses.
In Main Eq.~(3), $\mathbf F_j\equiv\mathbf F_{t_j}$,
and $\mathbf T_{t\to t_j}$ denotes the transformation
from current-frame coordinates to historical frame $t_j$.
The projected current and historical features are
\begin{equation}
\begin{aligned}
\mathbf Q_t^{\mathrm{bev}}&=\phi_q(\mathbf F_t),\\
\mathbf K_j&=\phi_m(\overline{\mathbf F}_{t_j}),
\end{aligned}
\end{equation}
where $\overline{\mathbf F}_{t_j}$ denotes the warped
historical BEV feature.
For historical slot $j\in\{1,2\}$, the spatial score map is
\begin{equation}
a_j=\phi_a(
[\mathbf Q_t^{\mathrm{bev}},\mathbf K_j,\eta_j]),
\end{equation}
where $\phi_a$ denotes a spatial scoring convolution and
$\eta_j=(3-j)/2$ encodes temporal slot order.
The validity mask combines spatial validity and frame
availability as
$v_j=v_j^{\mathrm{grid}}\land v_j^{\mathrm{frm}}$.
At BEV location $\mathbf p$, the temporal fusion weight is
\begin{equation}
w_j(\mathbf p)=
\begin{cases}
\displaystyle
\frac{\exp(a_j(\mathbf p))}
{\sum_{k:v_k(\mathbf p)=1}\exp(a_k(\mathbf p))},
& v_j(\mathbf p)=1,\\[6pt]
0, & \text{otherwise}.
\end{cases}
\label{eq:app_temporal_weights}
\end{equation}
with zero weights at locations without valid historical support.
The aggregated validity mask and historical representation are
\begin{equation}
\begin{aligned}
m_t&=\max_j v_j,\\
\mathbf M_t^{\mathrm{bev}}
&=\sum_j w_j\odot\mathbf K_j.
\end{aligned}
\end{equation}
The aggregated representation is integrated into
$\mathbf F_t$ through the residual projection $\phi_o$,
following Main Eq.~(3).
The temporal consistency objective $\mathcal L_{\mathrm{bev}}$
applies a masked Smooth L1 loss between
$\mathbf Q_t^{\mathrm{bev}}$ and
$\operatorname{sg}(\mathbf M_t^{\mathrm{bev}})$.

\paragraph{Historical Association and Motion Estimation.}
Historical detections are aligned to the current reference
frame and associated through Hungarian matching.
Matching costs incorporate spatial proximity, BEV appearance,
object dimensions, heading, and semantic compatibility.
Matched historical states are used to estimate planar
velocity $\widehat{\mathbf v}_i$ and angular velocity
$\widehat{\omega}_i$ over $t_2-t_1$.
The estimated motion is extrapolated over
$\Delta t_i=t-t_2$ and associated with current detections.

\paragraph{Evidence-based Reliability Estimation.}
For each matched object $i$, the reliability of historical
motion is evaluated as
\begin{equation}
R_i=
q_i^{\mathrm{assoc}}
\bigl(\epsilon+(1-\epsilon)H_i\bigr)
\bigl(\epsilon+(1-\epsilon)V_i\bigr)
(1-C_i),
\label{eq:app_reliability}
\end{equation}
where $q_i^{\mathrm{assoc}}$ is the product of historical
and forecast-to-current association confidence, and
$\epsilon$ is a fixed reliability coefficient.
The historical geometric and semantic support terms are
\begin{equation}
\begin{aligned}
H_i&=\sqrt{s_i^{\mathrm{old}}s_i^{\mathrm{recent}}},\\
V_i&=\sqrt{\pi_i^{\mathrm{old}}\pi_i^{\mathrm{recent}}},
\end{aligned}
\label{eq:app_evidence_support}
\end{equation}
where $s_i^{\mathrm{old}}$ and $s_i^{\mathrm{recent}}$
denote depth agreement at the matched historical locations,
and $\pi_i^{\mathrm{old}}$ and $\pi_i^{\mathrm{recent}}$
denote the corresponding vehicle-presence probabilities.
The free-space contradiction term $C_i$ is obtained from
forecast evidence $\mathbf e_i^{\mathrm{fore}}$ sampled
at the unattenuated motion forecast using the current
evidence context $\mathcal E_t$.
Visibility and occlusion cues further condition the
refinement network.

\paragraph{Motion-Prior Discrepancy.}
Following Main Eq.~(4), the planar object state is
\begin{equation}
\mathbf x_i=
(p_{x,i},p_{y,i},\theta_i,v_{x,i},v_{y,i})^\top,
\end{equation}
where $\mathbf p_i=(p_{x,i},p_{y,i})^\top$,
$\mathbf v_i=(v_{x,i},v_{y,i})^\top$, and $\theta_i$
denote planar position, velocity, and heading, respectively.
Let $\mathbf p_i^h$ and $\theta_i^h$ denote the most recent
matched historical position and heading.
The learned moving probability
$\mu_i=\sigma(z_i^{\mathrm{move}})$ modulates the
historical motion prior to construct the normalized
discrepancy:
\begin{equation}
\mathbf d_i=
\begin{bmatrix}
\displaystyle
\frac{
\mathbf p_i^h+
\mu_i\widehat{\mathbf v}_i\Delta t_i-
\mathbf p_i
}{2}
\\[6pt]
\displaystyle
\frac{
\operatorname{wrap}(
\theta_i^h+
\mu_i\widehat{\omega}_i\Delta t_i-
\theta_i)
}{0.6}
\\[6pt]
\displaystyle
\frac{
\mu_i\widehat{\mathbf v}_i-\mathbf v_i
}{10}
\end{bmatrix},
\label{eq:app_motion_discrepancy}
\end{equation}
where $\operatorname{wrap}(\theta)=
\operatorname{atan2}(\sin\theta,\cos\theta)$.
The denominators correspond to the component-wise
correction bounds $\mathbf b$ in Main Eq.~(4).

\paragraph{Bounded State Correction.}
The refinement network takes current and matched historical
object descriptors, geometry-semantic evidence, and motion
priors as input.
It predicts five residual components $\mathbf r_i$,
three motion-prior coefficient logits
$(z_i^p,z_i^\theta,z_i^v)$, a moving-probability logit
$z_i^{\mathrm{move}}$, and a refinement-gate logit $z_i^g$.
The motion-prior coefficients are
\begin{equation}
\boldsymbol\alpha_i=
\tanh\left(
(z_i^p,z_i^p,z_i^\theta,z_i^v,z_i^v)^\top
\right).
\end{equation}
Following Main Eq.~(4), the refined state is
\begin{equation}
\begin{aligned}
g_i&=m_i\sigma(z_i^g)R_i,\\
\mathbf x'_i
&=\mathbf x_i+
g_i\mathbf b\odot
\tanh(\mathbf r_i+
\boldsymbol\alpha_i\odot\mathbf d_i),
\end{aligned}
\label{eq:app_bounded_refinement}
\end{equation}
where $m_i$ indicates association validity and
$\mathbf b=(2,2,0.6,10,10)^\top$ specifies the
component-wise correction bounds.

\subsection{Optimization and Tracking}
\label{app:optimization}

\paragraph{Training Objectives.}
The overall objective follows Main Eq.~(5).
The detection objective $\mathcal L_{\mathrm{det}}$
combines base detection and recovery losses, including
center heatmap, box regression, and quality supervision.
The motion objective $\mathcal L_{\mathrm{motion}}$
comprises position Smooth L1 loss, orientation cosine loss,
velocity Smooth L1 loss, moving-state binary cross-entropy,
and positional correction regularization.
The identity objective $\mathcal L_{\mathrm{id}}$ applies
bidirectional cross-entropy over cosine similarities
scaled by temperature $\tau$ for matched ground-truth
instances across frames.

\paragraph{Training Configuration.}
We set $\epsilon=0.25$, $\tau=0.1$,
$\lambda_{\mathrm{bev}}=0.001$, and
$\lambda_{\mathrm{mot}}=0.2$.
The framework adopts stage-wise optimization, with the
identity objective incorporated during tracking training
using $\lambda_{\mathrm{id}}=0.1$.
Foundation models remain frozen, and historical detector
features are detached during training.

\paragraph{Identity Representation and Tracking.}
Object descriptors $\mathbf f_{s,i}$ and geometry-semantic
evidence vectors $\mathbf e_{s,i}$ are concatenated and
projected through a shared identity head to obtain
$\ell_2$-normalized embeddings $\mathbf z_i$, collected
in $\mathbf Z_s$ at timestamp $s$.
Refined detections $\mathcal B'_t$ and optional identity
embeddings $\mathbf Z_t$ are used for association.

\section{More Experimental Results}
\label{app:results}



\subsection{Qualitative Results}
\label{app:qual_res}

\begin{figure*}[t]
    \centering
    \includegraphics[width=1\linewidth]{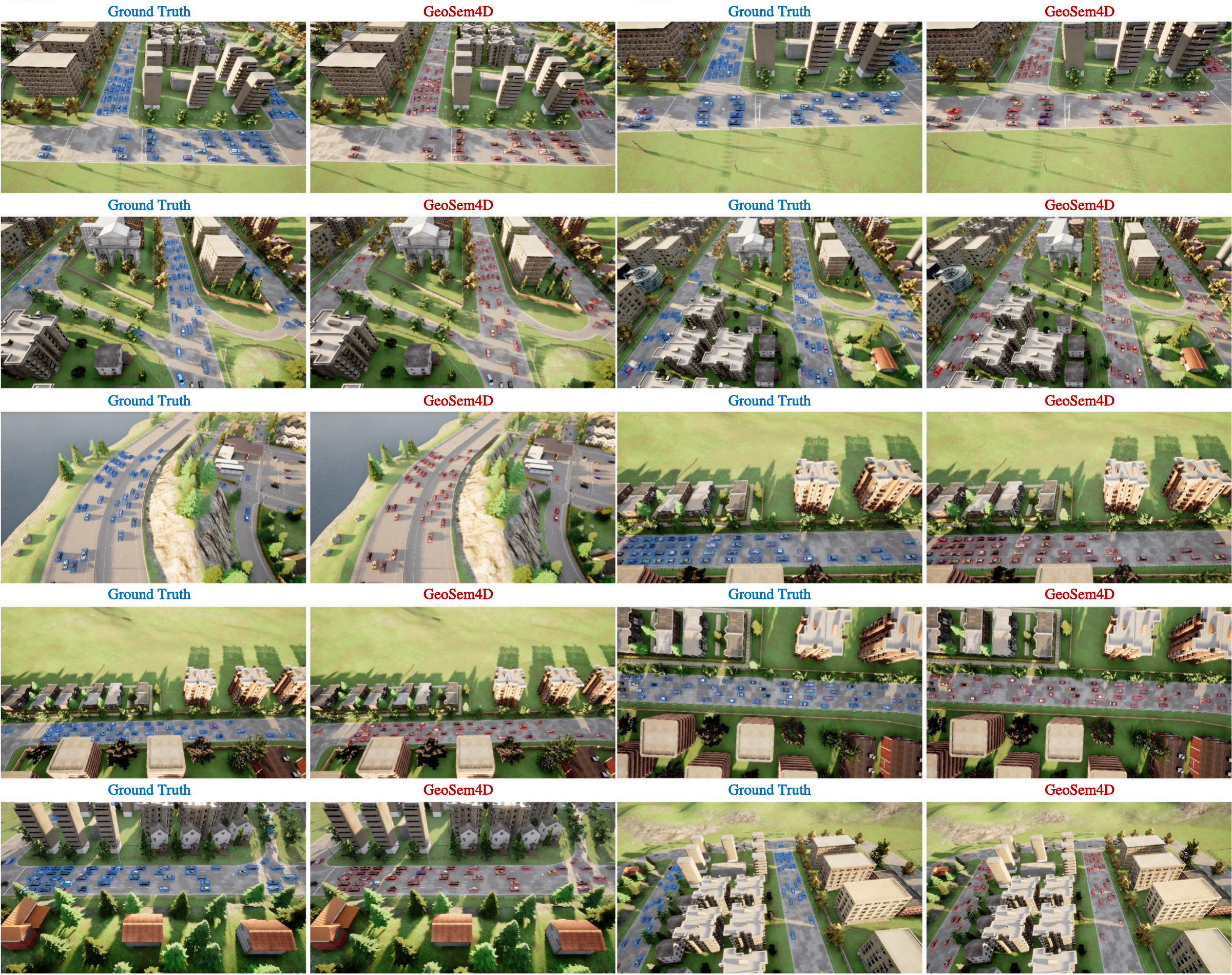}
    \caption{\textbf{Qualitative results on CoPerception-UAVs.}
    Comparison of object detections predicted by \method with ground-truth (GT) annotations across multiple multi-drone collaborative scenes.}
    \label{fig:qual_coperception}
    \vspace{-0.5cm}
\end{figure*}

\begin{figure*}[t]
    \centering
    \includegraphics[width=0.9\linewidth]{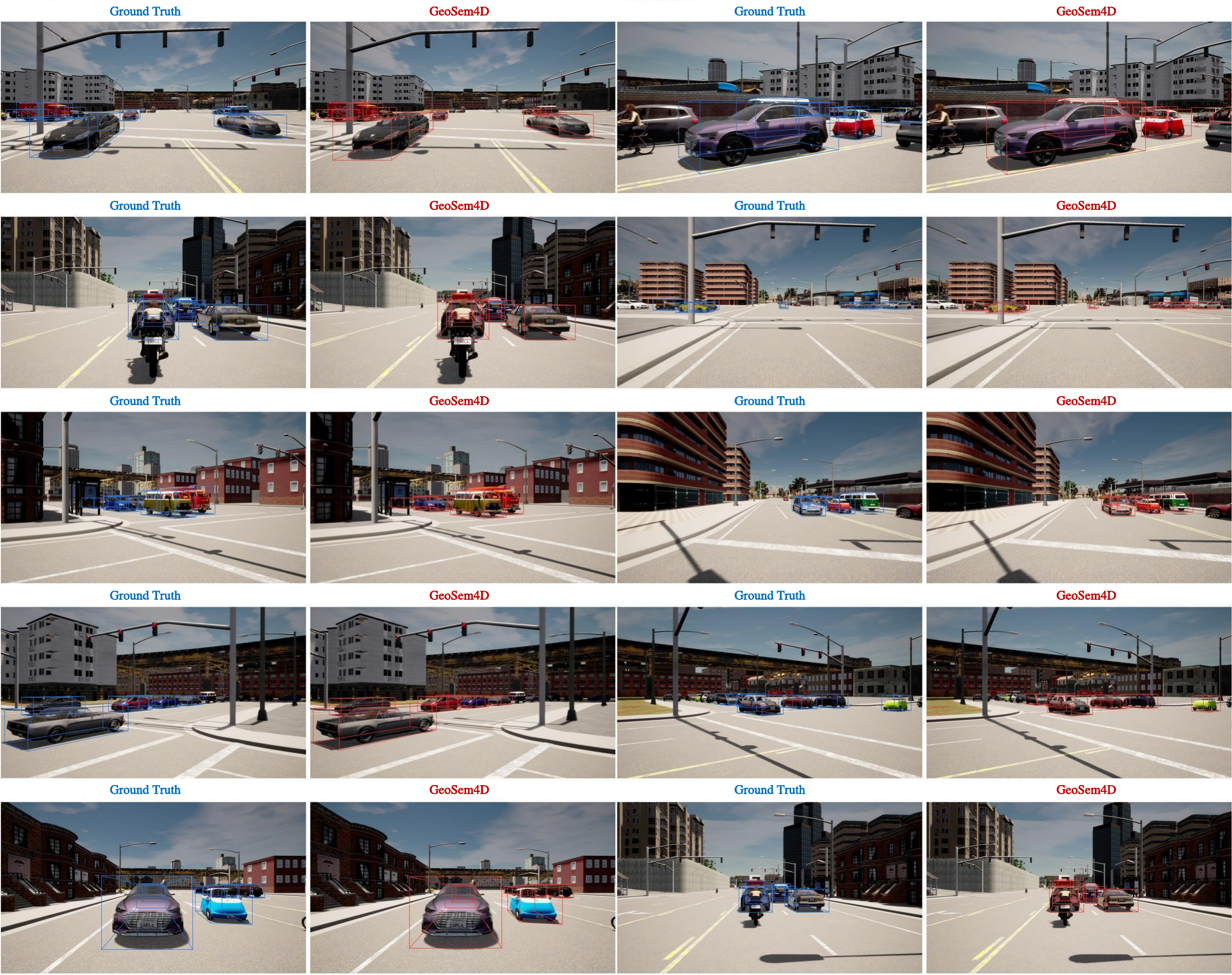}
    \caption{\textbf{Qualitative results on V2X-Sim.}
    Comparison of object detections predicted by \method with ground-truth (GT) annotations across multiple multi-vehicle collaborative scenes.}
    \label{fig:qual_v2xsim}
    \vspace{-0.5cm}
\end{figure*}

\begin{figure*}[t]
    \centering
    \includegraphics[width=0.9\linewidth]{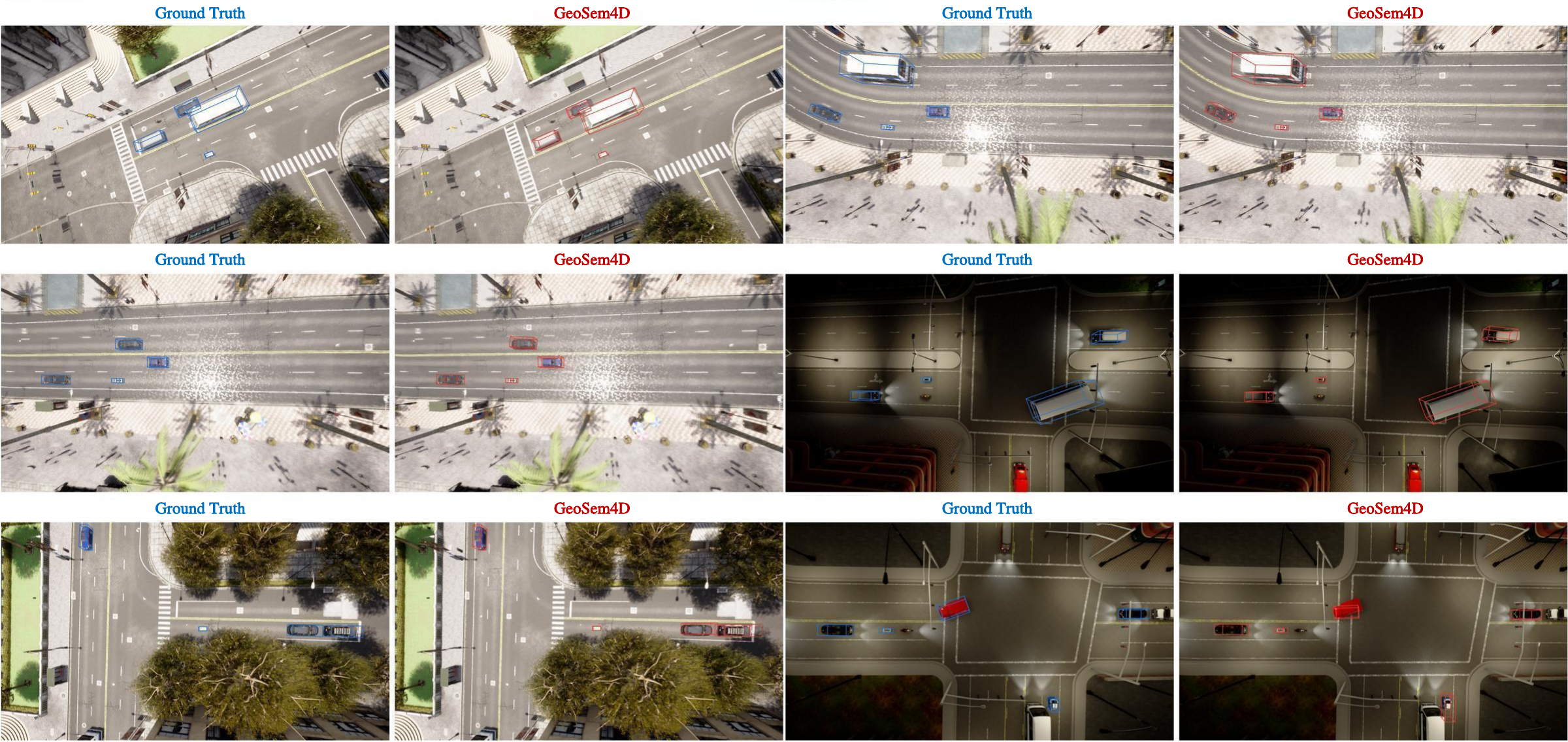}
    \caption{\textbf{Qualitative results on Griffin.}
    Comparison of object detections predicted by \method with ground-truth (GT) annotations across multiple aerial--ground collaborative scenes.}
    \label{fig:qual_griffin}
    \vspace{-0.5cm}
\end{figure*}

We provide additional qualitative results on CoPerception-UAVs,
V2X-Sim, and Griffin to complement the quantitative evaluation
of \method across diverse collaborative perception scenarios.
These datasets cover multi-drone, multi-vehicle, and heterogeneous
aerial--ground collaboration, characterized by varying observation
viewpoints, agent configurations, and object distributions.
As shown in Figs.~\ref{fig:qual_coperception},
\ref{fig:qual_v2xsim}, and \ref{fig:qual_griffin}, we compare
the predicted 3D bounding boxes with ground-truth (GT) annotations
across multiple representative scenes, providing a visual assessment
of spatial localization, bounding box geometry, orientation
estimation, and detection completeness. These qualitative results
further illustrate the applicability of \method across different
collaborative settings and observation conditions.


\begin{figure}[t]
    \centering
    \includegraphics[width=0.8\linewidth]{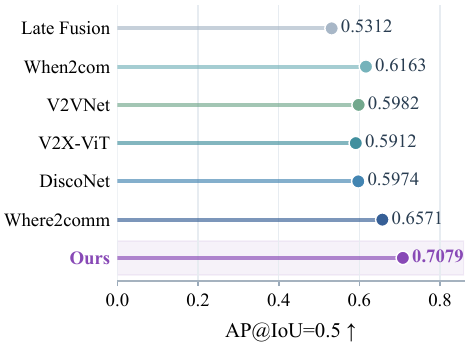}
    \caption{\textbf{Quantitative comparison on CoPerception-UAVs.}
    AP@IoU=0.5 of \method and six competing collaborative perception methods. \method achieves the highest AP of 0.7079, exceeding the strongest baseline, Where2comm, by 5.08 percentage points. Higher values indicate better detection performance.}
    \label{fig:app_coperception_ap}
    \vspace{-0.5cm}
\end{figure}

\subsection{Quantitative Results}
\label{app:quan_res}

We further evaluate \method on CoPerception-UAVs using Average 
Precision at an intersection-over-union threshold of 0.5 (AP@0.5), 
which assesses detection performance by accounting for both object 
recognition and bounding box localization. As shown in 
Fig.~\ref{fig:app_coperception_ap}, \method achieves the highest 
AP@0.5 of 0.7079, consistently outperforming all six competing 
methods, including conventional late fusion, communication-aware 
collaboration, and intermediate feature fusion approaches. 
Compared with the strongest baseline, Where2comm (0.6571), 
\method improves AP@0.5 by 5.08 percentage points, corresponding 
to a relative improvement of 7.73\%. These results demonstrate 
the effectiveness of incorporating geometry-semantic evidence 
into collaborative perception for accurate object localization 
and bounding box estimation. The performance gains on 
CoPerception-UAVs further complement the results on UAV3D, 
highlighting the applicability of \method across different 
multi-drone collaborative perception benchmarks.

\end{document}